\documentclass[11pt]{article}

\usepackage[preprint]{acl}

\usepackage{times}
\usepackage{latexsym}

\usepackage[T1]{fontenc}
\usepackage[utf8]{inputenc}

\usepackage{microtype}

\usepackage{inconsolata}

\usepackage{graphicx}
\usepackage{booktabs,array,tabularx,longtable}
\newcolumntype{L}[1]{>{\raggedright\arraybackslash}p{#1}}
\newcolumntype{Y}{>{\raggedright\arraybackslash}X}
\newcolumntype{C}{>{\centering\arraybackslash}X}
\usepackage{pifont}
\usepackage{CJKutf8}
\newcommand{\cmark}{\ding{51}}
\newcommand{\xmark}{\ding{55}}
\newcommand{\bench}{\textsc{BizTrans-Bench}}
\title{\bench{}: A Traceable, Layered Benchmark for Evaluating LLM Translation in Real-World Business Scenarios}

\author{%
    \textbf{Yuanchang Luo}\textsuperscript{1},
    \textbf{Duoyang Li}\textsuperscript{2},
    \textbf{Hengchao Shang}\textsuperscript{1},
    \textbf{Jiaxin Guo}\textsuperscript{1},
    \textbf{Zongyao Li}\textsuperscript{1}, \\
    \textbf{Jinlong Yang}\textsuperscript{1},
    \textbf{Sijing Liu}\textsuperscript{1},
    \textbf{Zhanglin Wu}\textsuperscript{1},
    \textbf{Daimeng Wei}\textsuperscript{1} \\[3pt]
    \textsuperscript{1}Institute of Media Technology and Experience Design, Huawei \\
    \textsuperscript{2}School of Cybersecurity, Northwestern Polytechnical University \\[3pt]
    {\small\texttt{\{luoyuanchang1,shanghengchao,guojiaxin1,lizongyao,}}\\
    {\small\texttt{yangjinlong7,liusijing1,wuzhanglin2,weidaimeng\}@huawei.com}}\\
    {\small\texttt{dyli@mail.nwpu.edu.cn}}%
}

\begin{document}
\maketitle

\begin{abstract}
The translation capability of large language models (LLMs) has improved rapidly, with open-source models approaching closed-source performance on major language pairs such as Chinese--English. Real business translation, however, is far more varied than existing benchmarks: inputs span plain text, structured documents, web pages, and the output of speech and text recognizers, each with distinct capability requirements. Existing benchmarks are \emph{disconnected from business scenarios} and their \emph{discriminability is saturated}. We propose \bench{}, to our knowledge the first benchmark that taxonomizes business translation input modalities and establishes a traceable derivation chain from \emph{business input modality} to \emph{capability requirements} to a \emph{layered framework} to \emph{test sets}. Thirteen capability items are organized into three tiers---\emph{Base Fidelity} $\rightarrow$ \emph{Constraint Adherence} $\rightarrow$ \emph{Cognitive Understanding}---and instantiated as 14 test sets. Agents automatically build every item from real-world text with minimal human effort; \emph{cyclic enhancement} rewrites candidates a strong-to-weak model panel fails to separate, and special-source subsets use real speech- and text-recognizer output without synthetic noise. Experiments on seven systems show overall-average spreads of 22.21 (ZH$\rightarrow$EN) and 26.76 (EN$\rightarrow$ZH) points: mainstream LLMs are saturated on the Base Fidelity tier but diverge markedly on Constraint Adherence, and the Cognitive Understanding tier is uniformly weak.
\end{abstract}

% =====================================================================
\section{Introduction}
\label{sec:intro}

The translation capability of LLMs has advanced rapidly: open-source families such as Qwen \citep{qwen2024qwen25,qwen2025qwen3} and DeepSeek \citep{deepseek2024v3,deepseek2026v4} approach, and in some cases surpass, traditional neural machine translation (NMT) systems \citep{vaswani2017attention} and some closed-source models on major pairs such as Chinese--English. A significant gap nevertheless persists between evaluation benchmarks and real business translation, at two levels.

\paragraph{Disconnection from business scenarios.} Existing benchmarks mostly use generic sentences (e.g., the Wikipedia sentences of FLORES-200 \citep{nllb2022}) and do not analyze the input modalities of real translation business: product titles and UI strings, PPT and PDF documents, HTML pages, ASR transcripts of meetings, and OCR output of product images each impose distinct capability requirements.

\paragraph{Saturated discriminability.} On generic sentences mainstream models are saturated: the GEMBA \citep{kocmi2023gemba} score range across 22 systems on FLORES-200 is merely 7.87 \citep{li2026hardmtbench}. Saturation masks true differences in business-critical capabilities such as entity accuracy, format-structure preservation, domain adaptation, and special-source comprehension. Table~\ref{tab:deficiencies} (Appendix~\ref{appendix:scenarios}) summarizes these and further deficiencies of existing benchmarks.

We therefore build the benchmark bottom-up along the chain ``business input modality $\rightarrow$ capability requirements $\rightarrow$ layered framework $\rightarrow$ test sets'' (Sections~\ref{sec:scenario}--\ref{sec:data}) and evaluate seven LLMs on it (Sections~\ref{sec:setup}--\ref{sec:results}). Our contributions are:
\begin{enumerate}
  \item \textbf{A traceable capability derivation framework.} To our knowledge, the first systematic taxonomy of business translation input modalities (text / documents / web pages, with ASR/OCR subcategories), with a complete derivation chain down to test sets. Unlike TransBench \citep{li2025transbench}, our layering derives directly from input modality and business complexity rather than a subjective partition of capability types.
  \item \textbf{A three-tier basic-dependency capability framework}, \emph{Base Fidelity} $\rightarrow$ \emph{Constraint Adherence} $\rightarrow$ \emph{Cognitive Understanding}: a prerequisite tendency rather than a strict necessity, which we verify empirically. Within it we formalize \emph{instruction-fidelity}, the failure mode of executing rather than translating instruction-bearing source text, and propose a dedicated test set.
  \item \textbf{Special-source text translation evaluation.} ASR transcript and OCR text translation are covered in one framework, using the real output of speech and text recognizers rather than synthetic noise.
  \item \textbf{Automated agent construction from real corpora.} Every \bench{} item derives from authentic text (public-source documents or the real output of speech and text recognizers); agents automatically mine, write, verify, and harden the items, and humans only set the capability specifications and audit the results. Data and evaluation scripts will be released.
\end{enumerate}

% =====================================================================
\section{Translation Business Scenario Analysis}
\label{sec:scenario}

\paragraph{Input modality taxonomy.}
\label{sec:taxonomy}
Translation business inputs, uniformly in the text modality, fall into three categories: (1) \emph{text translation}, covering plain text (UI strings, product titles, customer-service scripts, e-mails, news, marketing copy) and special-source texts (ASR transcripts of meetings, customer-service calls, and video subtitles; OCR text of product images, manuals, scanned documents, and signage); (2) \emph{document translation}, covering rich-format (PPT, PDF, Word), markup (Markdown, LaTeX), and structured-data documents (JSON, tables, CSV); and (3) \emph{web page translation} of HTML pages with DOM structure, inline styles, scripts, and SEO metadata. Audio and image translation take recognized text as input, so this paper involves no modality conversion; ASR transcripts and OCR texts remain in the text modality but carry noise introduced by their source modality.

\paragraph{Capability requirements.}
\label{sec:req-analysis}
Each scenario imposes specific requirements. UI string localization demands entity accuracy, length constraint, and delimiter preservation (placeholders such as \texttt{\{name\}} and \texttt{\%s}); product titles and descriptions add terminology consistency and cultural adaptation; and prompt-document translation triggers instruction-fidelity as an endogenous constraint. ASR transcripts carry homophone errors, repetitions, deletions, and missing punctuation, and OCR text carries look-alike characters, truncation, and lost layout; both require noise-robust translation and recovery of the source intent. Documents require layout, tag, and format-structure preservation (formulas, code, keys) together with terminology consistency and domain adaptation; web pages add DOM structure, HTML tags and attributes, length-limited metadata, and the disambiguation of text fragments detached from their DOM context. Tables~\ref{tab:special-source} and~\ref{tab:doc-scenarios} (Appendix~\ref{appendix:scenarios}) give the full analysis.

\paragraph{Capability items and the three-tier framework.}
\label{sec:mapping}
Consolidating this analysis yields 13 capability items (Table~\ref{tab:capabilities}, Appendix~\ref{appendix:capabilities}), each anchored to at least one concrete business scenario and organized by business complexity into three tiers: \textbf{Base Fidelity} (entity accuracy, delimiter preservation; sentence level), \textbf{Constraint Adherence} (terminology consistency, tag preservation, format-structure preservation, length constraint, layout preservation, instruction-fidelity; sentence to paragraph level), and \textbf{Cognitive Understanding} (domain adaptation, semantic disambiguation, cultural adaptation, personalized customization, special-source comprehension; paragraph level). The tiers follow a \emph{basic-dependency} relation, a prerequisite tendency rather than a hard logical constraint: when Base Fidelity fails, high scores on the upper tiers are of limited value, yet counterexamples such as ``good domain adaptation but wrong numerals'' exist, and diagnosing them is precisely our purpose. Special-source comprehension belongs to the top tier because its core challenge is to see through the noise and recover the source intent, a cognitive task.

% =====================================================================
\section{Related Work}
\label{sec:related}

\begin{table*}[tbp]
\centering
\small
\renewcommand{\arraystretch}{1.5}
\setlength{\tabcolsep}{3pt}
\begin{tabularx}{\textwidth}{@{}L{2.3cm}*{7}{C}@{}}
\toprule
\textbf{\hspace{0pt}Benchmark} & \textbf{\hspace{0pt}Scenario analysis} & \textbf{\hspace{0pt}Base Fidelity} & \textbf{\hspace{0pt}Constraint Adherence} & \textbf{\hspace{0pt}Domain/\allowbreak Style} & \textbf{\hspace{0pt}Source comprehension} & \textbf{\hspace{0pt}Special-source texts} & \textbf{\hspace{0pt}Discriminability} \\
\midrule
FLORES-200 & \xmark & \xmark & \xmark & \xmark & \xmark & \xmark & Saturated \\
IFMTBench & Partial & \xmark & \cmark & \xmark & \xmark & \xmark & Medium \\
HardMTBench & \xmark & \xmark & Terminology & \cmark & \xmark & \xmark & High \\
DiscoX & \xmark & \xmark & \xmark & \cmark & \cmark & \xmark & Medium \\
TransBench & \cmark & \xmark & Partial & \cmark & \xmark & \xmark & Medium \\
CSM-MTBench & \cmark & \xmark & \xmark & Style & Partial & \xmark & Medium \\
Seed-X-Challenge & \xmark & \xmark & \xmark & \xmark & Partial & \xmark & High \\
\textbf{\bench{} (ours)} & \textbf{\cmark} & \textbf{\cmark} & \textbf{\cmark} & \textbf{\cmark} & \textbf{\cmark} & \textbf{\cmark} & \textbf{High} \\
\bottomrule
\end{tabularx}
\caption{Comparison with related benchmarks. A \xmark{} under Base Fidelity denotes the absence of dedicated Base Fidelity test sets (entity/delimiter), not the absence of general translation-quality measurement.}
\label{tab:related}
\end{table*}

\paragraph{General and instruction-following benchmarks.} FLORES-200 \citep{nllb2022} is the de facto baseline over 200 languages, but scores for major pairs are saturated. WMT24++ \citep{deutsch2025wmt24pp} supports 55 languages, where LLM-based systems dominate, yet its automatic metrics still require human validation; CCEval \citep{lou2023cceval} is a Chinese-centric multilingual benchmark. We prioritize coverage of business scenarios and evaluation granularity over language breadth. IFMTBench \citep{sun2026ifmtbench} covers 7 constraints $\times$ 7 languages with gated $\times$ continuous multiplicative aggregation, but it measures \emph{exogenous} constraints imposed by the user in the prompt; our instruction-fidelity measures an \emph{endogenous} constraint arising from instruction-like source content, and we further cover LaTeX, web HTML, PPT, and length constraints.

\paragraph{Domain, discourse, and culture.} HardMTBench \citep{li2026hardmtbench} spans 12 knowledge-intensive domains with hardness bucketing. TransBench \citep{li2025transbench} targets e-commerce, finance, and industrial scenarios through a three-tier framework (basic language competence $\rightarrow$ domain proficiency $\rightarrow$ cultural adaptation) with tests for hallucination and robustness. Our framework differs in (1) layering derived from input modality and business complexity rather than capability type, (2) a basic-dependency relation instead of parallel, independently scorable tiers, (3) tag, layout, format-structure, instruction-fidelity, and ASR/OCR capability items absent from TransBench, and (4) traceability from input modality to test set. DiscoX \citep{zhao2025discox} evaluates discourse-level expert translation with the three-dimensional Metric-S; ``Be My Cheese?'' \citep{vandoren2026bemycheese} studies cultural localization through large-scale human evaluation; and Seed-X-Challenge \citep{cheng2025seedx} targets idioms, proverbs, poetry, slang, and abbreviations with 0--4 human ratings. Our semantic disambiguation and special-source comprehension items extend its notion of difficulty to the discourse level and to special-source texts, respectively.

\paragraph{Noisy and multimodal-source text.} MTNT \citep{michel2018mtnt} covers noisy Reddit text, NEO-BENCH \citep{zheng2024neobench} temporal neologism drift, CSM-MTBench \citep{zhao2026csmmtbench} Chinese social-media slang and style, and RedTrans-Bench \citep{guo2025redtrans} SNS cultural phenomena. Our special-source noise instead stems from speech$\rightarrow$ASR$\rightarrow$text and image$\rightarrow$OCR$\rightarrow$text pipelines (character errors, repetitions, deletions, truncations), which is fundamentally distinct from natural noise and neologism drift. Speech-side benchmarks such as MuST-C \citep{digangi2019mustc}, CoVoST 2 \citep{wang2020covost}, and the IWSLT shared tasks \citep{ahmad2024iwslt} have a single evaluation dimension and no OCR; document-level MT work \citep{maruf2021survey,voita2019context} addresses context but not structure preservation or source noise; and OCR efforts build models rather than evaluation resources. No existing work covers multimodal-source text translation evaluation in one framework. Table~\ref{tab:related} compares representative benchmarks.

% =====================================================================
\section{Data Construction}
\label{sec:data}

\begin{figure*}[tbp]
\centering
\includegraphics[width=0.77\textwidth]{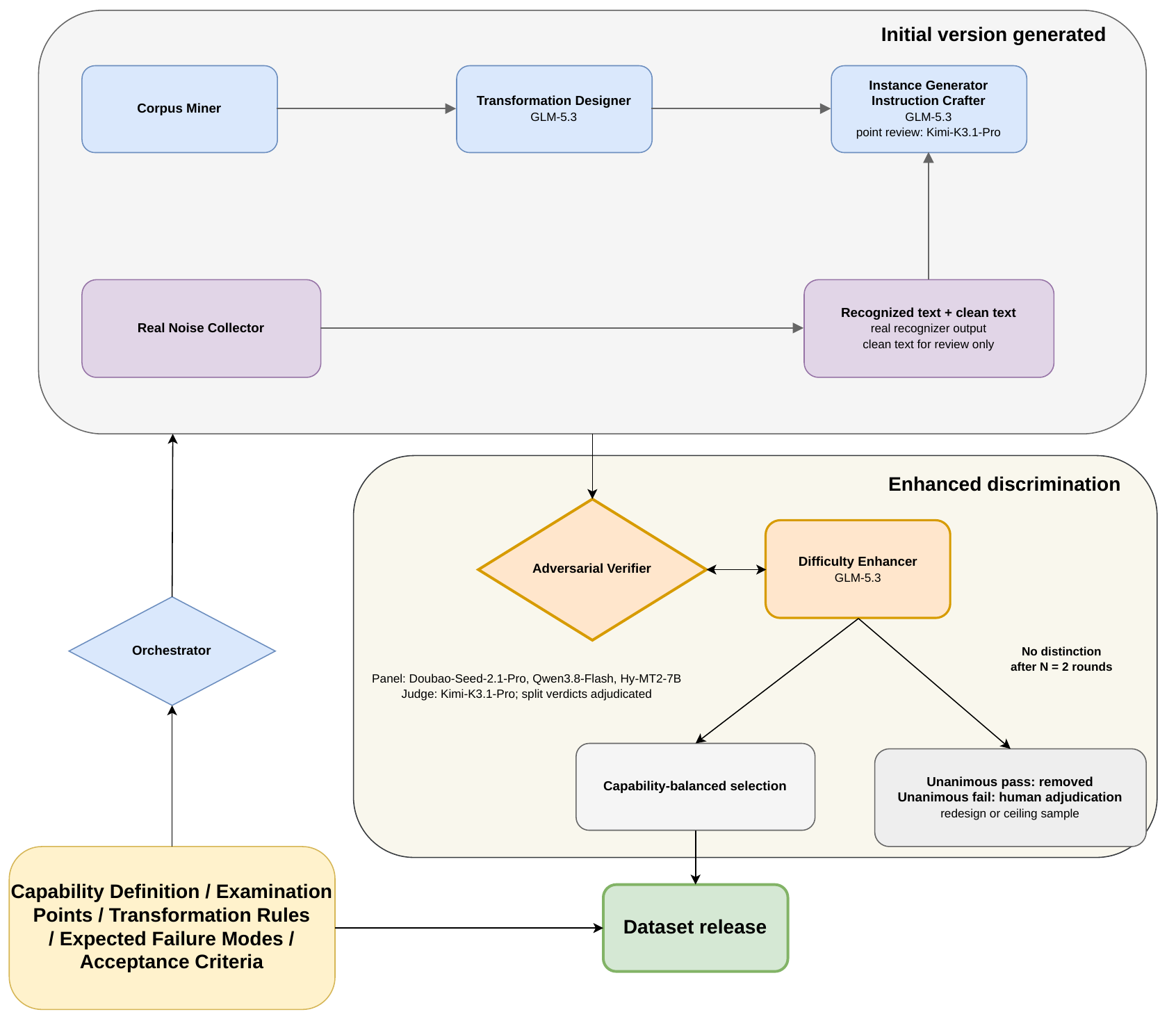}
\caption{The multi-agent data-construction pipeline of \bench{}, with the cyclic-enhancement loop highlighted.}
\label{fig:pipeline}
\end{figure*}

\paragraph{Design principles.}
\label{sec:principles}
Each test set is driven by a concrete business scenario and maps one-to-one to a capability item, so that weaknesses can be localized; the three tiers are evaluated and reported independently; and discriminability comes first: difficulty bucketing and cyclic enhancement keep the benchmark from saturating. Each capability item is frozen into a \emph{capability specification} (definition, test points, source-text requirements, transformation rules, expected failure modes, difficulty dimensions, and acceptance criteria) that serves as the input contract for all agents; Table~\ref{tab:testsets} (Appendix~\ref{appendix:test-matrix}) gives the complete test-set matrix. Agents handle mining, transformation, generation, and preliminary verification, while humans perform layered validation, with full verification of key subsets and random-sampling inspection of the rest. Every item keeps a complete provenance trail for reproducibility and contamination auditing.

\paragraph{Test set design.}
\label{sec:design}
\bench{} comprises 14 test sets of 400 items each, 5,600 in total, covering both directions of Chinese--English, the highest-frequency business pair: 2,042 ZH$\rightarrow$EN and 3,558 EN$\rightarrow$ZH items. Each item holds a source, its direction, and one test point: the examined span, 1--3 pass and 1--3 fail criteria, and any length or customization request shown to the translator; no reference translation is kept. An item is translated only in the direction its source language sets; every test set has items in both directions, no source appears in both, and the split varies by test set (e.g., terminology consistency: 26 ZH$\rightarrow$EN vs.\ 374 EN$\rightarrow$ZH; Appendix~\ref{appendix:stats}), so the two directions are compared on different items. Length limits apply only to complete headings, interface strings, and table cells; each budget lies halfway between a natural and a concise faithful translation by the panel's strongest system, both checked by a reviewer (Appendix~\ref{appendix:construction}): a research control, not a product limit. A customization item carries one request (style, terminology mapping, or fixed phrasing); an instruction-fidelity item embeds an instruction or question to be translated, not executed or answered.

\paragraph{Agent roles.}
\label{sec:agents}
Eight agent roles collaborate (Figure~\ref{fig:pipeline}; Appendix~\ref{appendix:agents}): the \emph{Orchestrator} schedules the pipeline, the \emph{Corpus Miner} extracts candidate texts, the \emph{Transformation Designer} and \emph{Instance Generator} turn them into test items, the \emph{Adversarial Verifier} checks discriminability, the \emph{Difficulty Enhancer} rewrites non-discriminative candidates, and two dedicated roles serve ASR/OCR (\emph{Real Noise Collector}) and instruction-fidelity (\emph{Instruction Crafter}). Generation and enhancement use GLM-5.3; length requests are reviewed by Qwen3.8-Max, and test-point validity and verdicts by Kimi-K3.1-Pro.

\paragraph{Adversarial verification and cyclic enhancement.}
\label{sec:quality}
A panel of three systems, from strong to weak Doubao-Seed-2.1-Pro, Qwen3.8-Flash, and Hy-MT2-7B, translates each candidate and the judge rules on each translation; when the three verdicts disagree, one disagreement review over the three anonymous translations settles them. A candidate on which the panel splits is retained. If all systems pass, the candidate is non-discriminative and the Difficulty Enhancer rewrites it for re-verification, for at most $N{=}2$ rounds, each recorded in the provenance chain; candidates the panel still passes unanimously after $N$ rounds are removed before release, so enhancement raises discriminability without guaranteeing it for every remaining item. Candidates that all systems fail are adjudicated by humans and either redesigned or kept as \emph{ceiling items} (Appendix~\ref{appendix:agents}). Humans also confirm capability specifications, spot-check mining strategies, and sign off quality and difficulty buckets before release.

\paragraph{Construction branches.}
\label{sec:branches}
Twelve test sets follow the real-text mining branch: corpus mining $\rightarrow$ transformation design $\rightarrow$ instance generation $\rightarrow$ adversarial verification, with automatic structural validity checks added for structure-oriented sets. The ASR and OCR sets follow the multimodal branch: the Real Noise Collector runs a recognizer over real recordings or document images and pairs its output with the clean text, without synthetic noise. ASR inputs are read-speech recordings from LibriSpeech (English) and AISHELL-1 (Mandarin) transcribed by Qwen3-ASR-1.7B; OCR inputs are MDN Web Docs paragraphs rendered as images and recognized by GLM-OCR. The clean text is kept for review only, and each difficulty label names the observed error mechanism (e.g., phonetic confusion, glyph corruption, boundary reconstruction).

% =====================================================================
\section{Experimental Setup}
\label{sec:setup}

\paragraph{Evaluated systems.}
\label{sec:models}
We evaluate the flagship Qwen3.8-Max \citep{alibaba2026qwen38max} as an upper-bound reference; the open-weight DeepSeek-V4-Pro, a second upper-bound reference, and DeepSeek-V4-Flash, a lightweight control \citep{deepseek2026v4}; the open-source Qwen3 family at 32B (the primary evaluation target), 8B, and 4B for scale analysis \citep{qwen2025qwen3}; and the dedicated MT model Hy-MT2-7B \citep{zheng2026hymt2} for a specialized-versus-general comparison. Hy-MT2-7B also sits on the construction panel (Section~\ref{sec:quality}), so its scores carry a selection effect; Qwen3.8-Max only reviews length requests and their calibrations during construction, never translating or judging candidates; the other construction models are not evaluated.

\paragraph{Data and scoring.}
\label{sec:method}
Every test set is scored by an LLM judge \citep{kocmi2023gemba} against each test point's pass and fail criteria; the judge returns pass or fail, and a missing translation fails. We report pass rates per test set, counting unfinished items as not passed.

\paragraph{Protocol.}
\label{sec:protocol}
Decoding uses temperature $=0$ (greedy) or a fixed seed uniformly, ensuring reproducibility. All systems receive the same direction-specific translation prompt (Appendix~\ref{appendix:prompt}), and ASR transcripts and OCR texts are fed directly as text, without audio or images.

% =====================================================================
\section{Results and Analysis}
\label{sec:results}

\subsection{Overall Performance}
\label{sec:res-overall}

Table~\ref{tab:overall} reports equal-weighted average pass rates over the 14 test sets,\footnote{Special-source comprehension is evaluated by two separate test sets (ASR transcripts and OCR texts), so the 14 test sets cover the 13 capability items of Table~\ref{tab:capabilities}.} with the directional gap $\Delta$ (EN$\rightarrow$ZH average minus ZH$\rightarrow$EN average) and the direction imbalance $D$ (mean absolute per-item difference between the two directions).
Overall averages span 22.21 points in ZH$\rightarrow$EN (62.67--84.88) and 26.76 points in EN$\rightarrow$ZH (59.23--85.99), in stark contrast to the 7.87-point range across 22 systems on FLORES-200 (Section~\ref{sec:intro}); \bench{} thereby restores the cross-system discriminability that generic sentence-level benchmarks have lost. Qwen3.8-Max attains the best average in both directions (84.88/85.99). Direction preference is system-dependent: the three Qwen3 scales and DeepSeek-V4-Pro score higher in ZH$\rightarrow$EN, whereas Hy-MT2-7B, DeepSeek-V4-Flash, and Qwen3.8-Max favor EN$\rightarrow$ZH; the Qwen3 preference is overturned by a single item, layout preservation, which collapses in EN$\rightarrow$ZH (0.00/17.70/0.48). The three strongest systems exhibit the three smallest $D$ values (3.44, 6.72, and 7.19), whereas the others span 9.99--15.53: stronger systems have not only higher scores but also flatter, more direction-robust profiles.

\begin{table}[tbp]
\centering
\small
\setlength{\tabcolsep}{4pt}
\begin{tabular}{lrrrr}
\toprule
\textbf{Model} & \textbf{ZH$\rightarrow$EN} & \textbf{EN$\rightarrow$ZH} & $\Delta$ & $D$ \\
\midrule
Qwen3-4B & 62.67 & 59.23 & $-$3.45 & 15.53 \\
Qwen3-8B & 65.59 & 63.72 & $-$1.88 & 13.39 \\
Qwen3-32B & 72.08 & 68.80 & $-$3.28 & 9.99 \\
Hy-MT2-7B & 64.98 & 71.21 & +6.23 & 11.36 \\
DS-V4-Flash & 78.92 & 81.54 & +2.62 & 7.19 \\
DS-V4-Pro & 81.88 & 77.66 & $-$4.23 & 6.72 \\
Qwen3.8-Max & 84.88 & 85.99 & +1.11 & 3.44 \\
\bottomrule
\end{tabular}
\caption{Overall performance: equal-weighted average pass rates (\%) over the 14 test sets. $\Delta$ = EN$\rightarrow$ZH average $-$ ZH$\rightarrow$EN average; $D$ = mean absolute per-item difference between the two directions. DS-V4-Flash / DS-V4-Pro denote DeepSeek-V4-Flash / DeepSeek-V4-Pro. $\Delta$ and $D$ are computed from unrounded per-item scores and may differ from the rounded values shown by up to 0.01.}
\label{tab:overall}
\end{table}

\subsection{Tier-wise Capability Analysis}
\label{sec:res-layers}

\begin{table*}[tbp]
\centering
\resizebox{\textwidth}{!}{%
\begin{tabular}{lccccccc}
\toprule
\textbf{Capability item} & \textbf{Qwen3-4B} & \textbf{Qwen3-8B} & \textbf{Qwen3-32B} & \textbf{Hy-MT2-7B} & \textbf{DS-V4-Flash} & \textbf{DS-V4-Pro} & \textbf{Qwen3.8-Max} \\
\midrule
Entity accuracy & 81.40 & 86.05 & 90.70 & \textbf{97.67} & \textbf{97.67} & 95.35 & 95.35 \\
Delimiter preservation & 94.55 & 96.04 & 98.02 & 90.10 & \textbf{99.01} & 97.52 & 96.04 \\
\midrule
Terminology consistency & 96.15 & 96.15 & \textbf{100.00} & \textbf{100.00} & 96.15 & \textbf{100.00} & \textbf{100.00} \\
Tag preservation & 72.95 & 80.19 & 95.17 & 95.65 & 96.14 & \textbf{96.62} & 96.14 \\
Format-structure preservation & 51.49 & 52.48 & 74.75 & 66.34 & 66.34 & \textbf{81.68} & 65.84 \\
Length constraint & 5.64 & 4.10 & 3.08 & 1.54 & 3.59 & 36.92 & \textbf{41.54} \\
Layout preservation & 86.39 & 73.30 & 65.97 & 53.40 & 86.39 & 76.96 & \textbf{100.00} \\
Instruction-fidelity & 97.06 & 99.02 & \textbf{99.51} & 98.04 & 97.55 & \textbf{99.51} & \textbf{99.51} \\
\midrule
Domain adaptation & 66.67 & 73.33 & 82.22 & 68.89 & 91.11 & \textbf{97.78} & 95.56 \\
Semantic disambiguation & 60.69 & 64.74 & 79.19 & 57.23 & 86.13 & 88.44 & \textbf{91.33} \\
Cultural adaptation & 60.24 & 68.67 & 82.53 & 66.27 & 92.17 & 90.96 & \textbf{93.98} \\
Personalized customization & 22.56 & 29.23 & 30.26 & 19.49 & 68.21 & 51.79 & \textbf{68.72} \\
OCR text translation & 59.26 & 62.04 & 71.30 & 57.41 & 75.00 & 78.70 & \textbf{79.63} \\
ASR transcript translation & 22.35 & 32.94 & 36.47 & 37.65 & 49.41 & 54.12 & \textbf{64.71} \\
\bottomrule
\end{tabular}}
\caption{Per-capability pass rates (\%), ZH$\rightarrow$EN. Rows are grouped by tier from top to bottom---Base Fidelity, Constraint Adherence, Cognitive Understanding---separated by rules; best result(s) per row in \textbf{bold}.}
\label{tab:zh-en}
\end{table*}

\begin{table*}[tbp]
\centering
\resizebox{\textwidth}{!}{%
\begin{tabular}{lccccccc}
\toprule
\textbf{Capability item} & \textbf{Qwen3-4B} & \textbf{Qwen3-8B} & \textbf{Qwen3-32B} & \textbf{Hy-MT2-7B} & \textbf{DS-V4-Flash} & \textbf{DS-V4-Pro} & \textbf{Qwen3.8-Max} \\
\midrule
Entity accuracy & 91.88 & 96.36 & 97.48 & 96.36 & 98.88 & 98.60 & \textbf{99.72} \\
Delimiter preservation & 90.40 & 91.92 & 95.45 & 76.77 & \textbf{96.97} & 94.44 & 95.96 \\
\midrule
Terminology consistency & 90.37 & 95.45 & 97.06 & 94.12 & \textbf{98.93} & 97.59 & 98.66 \\
Tag preservation & 60.10 & 73.06 & 94.30 & 96.89 & 97.41 & 97.41 & \textbf{99.48} \\
Format-structure preservation & 67.17 & 70.20 & 74.75 & 61.62 & 74.75 & \textbf{75.76} & 64.65 \\
Length constraint & 16.59 & 17.56 & 10.24 & 12.68 & 24.39 & 25.85 & \textbf{50.73} \\
Layout preservation & 0.00 & 17.70 & 0.48 & 94.74 & 74.75 & 67.46 & \textbf{100.00} \\
Instruction-fidelity & 97.96 & 97.45 & 98.47 & 95.92 & 98.47 & 96.94 & \textbf{99.49} \\
\midrule
Domain adaptation & 79.72 & 82.64 & 87.61 & 84.23 & \textbf{93.80} & \textbf{93.80} & \textbf{93.80} \\
Semantic disambiguation & 48.02 & 51.54 & 66.96 & 56.83 & 77.53 & 74.01 & \textbf{89.87} \\
Cultural adaptation & 54.27 & 57.26 & 74.79 & 58.12 & 82.48 & 82.91 & \textbf{87.61} \\
Personalized customization & 17.56 & 16.10 & 31.22 & 38.05 & \textbf{71.71} & 39.51 & 65.85 \\
OCR text translation & 89.73 & 91.44 & 93.15 & 88.96 & \textbf{96.58} & 92.12 & 94.52 \\
ASR transcript translation & 25.40 & 33.33 & 41.27 & 41.59 & 54.92 & 50.79 & \textbf{63.49} \\
\bottomrule
\end{tabular}}
\caption{Per-capability pass rates (\%), EN$\rightarrow$ZH. Row grouping and conventions follow Table~\ref{tab:zh-en}.}
\label{tab:en-zh}
\end{table*}

Tables~\ref{tab:zh-en} and~\ref{tab:en-zh} report per-capability pass rates in the two directions, grouped by our three tiers.

\paragraph{Base Fidelity: near saturation.} Delimiter preservation stays above 90\% for every system in ZH$\rightarrow$EN, and entity accuracy stays within 81.40--99.72\% across systems and directions, with only Qwen3-4B (81.40) below 85\%. The most salient weak spot is Hy-MT2-7B at 76.77\% on EN$\rightarrow$ZH delimiter preservation, the only sub-90\% case in that direction. Apart from such isolated weak spots, this tier no longer separates mainstream systems, which is precisely the saturation regime to which generic sentence-level benchmarks are confined.

\paragraph{Constraint Adherence: the discriminative middle.} Terminology consistency ($\geq$90.37\%) and instruction-fidelity ($\geq$95.92\%) are near saturated, while the other items discriminate sharply. Tag preservation spans 60.10--99.48\% and scales steeply within the Qwen3 family (60.10/73.06/94.30 in EN$\rightarrow$ZH), and format-structure preservation spans 51.49--81.68\% in ZH$\rightarrow$EN. Length constraint yields the lowest scores of any test set in ZH$\rightarrow$EN (1.54--41.54\%, five of seven systems below 6\%), and layout preservation the widest spread in EN$\rightarrow$ZH (0.00--100.00\%), where all three Qwen3 scales collapse (0.00/17.70/0.48) while Hy-MT2-7B and Qwen3.8-Max reach 94.74\% and 100.00\%. Constraint Adherence is thus the transition tier: parts of it are saturated, while others remain strongly discriminative.

\begin{table}[tbp]
\centering
\footnotesize
\setlength{\tabcolsep}{2pt}
\begin{tabular}{lcccc}
\toprule
 & \multicolumn{2}{c}{\textbf{ZH$\rightarrow$EN}} & \multicolumn{2}{c}{\textbf{EN$\rightarrow$ZH}} \\
\cmidrule(lr){2-3} \cmidrule(lr){4-5}
\textbf{Comparison} & \textbf{W/T/L} & \textbf{Avg.} & \textbf{W/T/L} & \textbf{Avg.} \\
\midrule
Qwen3-8B vs.\ Qwen3-4B & 11/1/2 & +2.92 & 12/0/2 & +4.49 \\
Qwen3-32B vs.\ Qwen3-8B & 12/0/2 & +6.49 & 12/0/2 & +5.09 \\
\midrule
Hy-MT2-7B vs.\ Qwen3-8B & 5/0/9 & $-$0.61 & 7/1/6 & +7.49 \\
\bottomrule
\end{tabular}
\caption{Pairwise comparisons over the 14 test sets. W/T/L = wins/ties/losses of the left system against the right one; Avg.\ diff.\ = mean per-item difference in pass-rate points (positive favors the left system). Top: within-family scale comparisons; bottom: the specialized 7B MT model vs.\ the general-purpose Qwen3-8B.}
\label{tab:pairwise}
\end{table}

\paragraph{Cognitive Understanding: uniformly weak.} ASR transcript translation remains among the weakest test sets in both directions: even Qwen3.8-Max passes only 64.71\% (ZH$\rightarrow$EN) and 63.49\% (EN$\rightarrow$ZH), and Qwen3-4B falls below 30\% in both. Personalized customization is similarly weak, with the four smaller systems at 16.10--38.05\% in EN$\rightarrow$ZH and the three strongest at 39.51--71.71\%, and semantic disambiguation, cultural adaptation, and domain adaptation remain far from saturation for smaller systems (Qwen3-4B semantic disambiguation: 60.69\%/48.02\%). OCR text translation is markedly asymmetric, 88.96--96.58\% in EN$\rightarrow$ZH versus 57.41--79.63\% in ZH$\rightarrow$EN: recovering noisy OCR sources is substantially harder when the target language is English. These patterns empirically support the design of Section~\ref{sec:mapping}: a saturated bottom, a discriminative middle, and a uniformly weak top.

\subsection{Scaling Effects within the Qwen Family}
\label{sec:res-scale}

The top of Table~\ref{tab:pairwise} compares adjacent Qwen scales. Scaling still improves most capabilities: Qwen3-8B outperforms Qwen3-4B on 11 of 14 items in ZH$\rightarrow$EN (+2.92 points on average) and 12 of 14 in EN$\rightarrow$ZH (+4.49), and Qwen3-32B outperforms Qwen3-8B on 12 of 14 in both directions (+6.49/+5.09), losing only length constraint and layout preservation. By tier, Base Fidelity improves only modestly (delimiter preservation: 94.55/96.04/98.02 in ZH$\rightarrow$EN), the gain concentrates in Cognitive Understanding (+15.03 points per item from 4B to 32B; cultural adaptation 60.24/68.67/82.53), and Constraint Adherence gains least (+4.80) because layout preservation (86.39/73.30/65.97 in ZH$\rightarrow$EN; 0.00/17.70/0.48 in EN$\rightarrow$ZH) and length constraint (5.64/4.10/3.08 in ZH$\rightarrow$EN) invert the scaling trend. Scale thus primarily purchases Cognitive Understanding rather than Base Fidelity, and does not uniformly improve Constraint Adherence items such as layout preservation and length constraint.

\subsection{Specialized MT Model vs.\ General LLM}
\label{sec:res-mt}

The bottom of Table~\ref{tab:pairwise} compares the 7B specialized Hy-MT2-7B with the 8B general-purpose Qwen3-8B, and the outcome is direction-dependent. Hy-MT2-7B trails slightly in ZH$\rightarrow$EN (64.98 vs.\ 65.59; $-$0.61 per item over 5/0/9) but leads by a wide margin in EN$\rightarrow$ZH (71.21 vs.\ 63.72; $+$7.49 over 7/1/6), for a clear combined advantage (68.09 vs.\ 64.65). Its EN$\rightarrow$ZH lead rests on a few high-margin wins, namely layout preservation (94.74 vs.\ 17.70), tag preservation (96.89 vs.\ 73.06), and personalized customization (38.05 vs.\ 16.10), whereas its ZH$\rightarrow$EN deficit concentrates in layout preservation (53.40 vs.\ 73.30), length constraint (1.54 vs.\ 4.10), and several cognitive items. Specialized translation training therefore outperforms general-purpose scaling in aggregate, but the advantage is direction- and capability-specific rather than uniform.

\subsection{Frontier Systems and Measurement Granularity}
\label{sec:res-frontier}

The three strongest systems, DeepSeek-V4-Flash, DeepSeek-V4-Pro, and Qwen3.8-Max, are clearly separated: Qwen3.8-Max leads the combined average by more than five points (85.44 vs.\ 80.23 and 79.77), while the two DeepSeek models stay within 0.46 points of each other and trade item-level victories. The separation is driven above all by length constraint and layout preservation: Qwen3.8-Max is the only system that preserves layout at ceiling in both directions (100.00/100.00) and the only one exceeding 40\% on length constraint (41.54/50.73, vs.\ at most 36.92/25.85 for the others); it also posts the best scores on ASR transcript translation and semantic disambiguation in both directions.

Two implications follow. First, item-level differences among mid-sized systems reflect genuine capability differences, whereas between the two DeepSeek models they are better interpreted as fluctuation; the five-point lead of Qwen3.8-Max, concentrated in length and layout control, is a genuine capability gap. Second, per-capability sentence-level scores leave diminishing headroom once a system masters the Constraint Adherence tier, so evaluation of large models should shift toward the document level, where one passage exercises several capability items and overall textual quality becomes decisive.

% =====================================================================
\section{Conclusion}
\label{sec:conclusion}

We presented \bench{}, a layered benchmark that derives LLM translation capabilities from real business input modalities, organizes them into three basic-dependency tiers including instruction-fidelity and special-source comprehension, and builds its test sets automatically from real-world text with collaborating agents, using cyclic enhancement to raise discriminability. It restores cross-system discriminability (overall-average spreads of 22.21 and 26.76 points vs.\ 7.87 across 22 systems on FLORES-200) and localizes weaknesses in business-critical capabilities; we call on the community to attend to the evaluation gap in special-source text translation.

% =====================================================================
\section{Limitations}
\label{sec:limitations}

\bench{} has several limitations. \textbf{(1) Language coverage.} We focus on Chinese--English, the highest-frequency business pair; extending the framework to other pairs requires re-deriving scenario-specific capability items. \textbf{(2) Granularity.} Current test sets are sentence- or paragraph-level; document-level items that jointly exercise multiple capability items are under construction (Section~\ref{sec:res-frontier}). \textbf{(3) Anchored discriminability.} Cyclic enhancement anchors discriminability to the construction panel (Doubao-Seed-2.1-Pro, Qwen3.8-Flash, and Hy-MT2-7B). Hy-MT2-7B is also evaluated, so its scores carry a selection effect; as frontier models advance, the panel should be periodically refreshed, and discriminability among top-tier systems is not guaranteed. \textbf{(4) Metric reliability.} Pass rates on smaller test sets carry nonnegligible variance, and LLM-judged items inherit judge biases; significance testing and multi-judge ensembling are left to future work. \textbf{(5) The basic-dependency relation} among the three tiers is an empirically supported tendency rather than a causal claim; we use it as a reporting structure, not a proven prerequisite. \textbf{(6) Source exposure.} Sources were not probed for memorization. OCR items are recognized from rendered MDN Web Docs paragraphs, whose Chinese and English pages translate each other, and other sources (e.g., Kubernetes documentation and software interface strings) also have published translations, so models may have seen the target text; rendered pages also lack capture noise such as blur and perspective distortion.

\section*{Ethics Statement}

All source texts, recordings, and documents come from publicly available resources and are used under their original licenses (e.g., CC BY, CC BY-SA, Apache-2.0, GPL); speech comes from the public LibriSpeech and AISHELL-1 corpora, and no new personal data were collected. All human review and annotation were done by the authors; no crowdworkers or paid annotators were involved. \bench{} will be released for research and evaluation under the original licenses of its sources, with per-item attribution.

% =====================================================================
\bibliography{custom}

@article{nllb2022,
  title   = {No Language Left Behind: Scaling Human-Centered Machine Translation},
  author  = {{NLLB Team} and Costa-juss{\`a}, Marta R. and Cross, James and {\c{C}}elebi, Onur and Elbayad, Maha and Heafield, Kenneth and Heffernan, Kevin and Kalbassi, Elahe and Lam, Janice and Licht, Daniel and Maillard, Jean and Sun, Anna and Wang, Skyler and Wenzek, Guillaume and Youngblood, Al and Akula, Bapi and Barrault, Lo{\"i}c and Mejia Gonzalez, Gabriel and Hansanti, Prangthip and Hoffman, John and Jarrett, Semarley and Sadagopan, Kaushik Ram and Rowe, Dirk and Spruit, Shannon and Tran, Chau and Andrews, Pierre and Ayan, Necip Fazil and Bhosale, Shruti and Edunov, Sergey and Fan, Angela and Gao, Cynthia and Goswami, Vedanuj and Guzm{\'a}n, Francisco and Koehn, Philipp and Mourachko, Alexandre and Ropers, Christophe and Saleem, Safiyyah and Schwenk, Holger and Wang, Jeff},
  journal = {arXiv preprint arXiv:2207.04672},
  year    = {2022}
}

@article{deutsch2025wmt24pp,
  title   = {{WMT24++}: Expanding the Language Coverage of {WMT24} to 55 Languages \& Dialects},
  author  = {Deutsch, Daniel and Briakou, Eleftheria and Caswell, Isaac and Finkelstein, Mara and Galor, Rebecca and Juraska, Juraj and Kovacs, Geza and Lui, Alison and Rei, Ricardo and Riesa, Jason and Rijhwani, Shruti and Riley, Parker and Salesky, Elizabeth and Trabelsi, Firas and Winkler, Stephanie and Zhang, Biao and Freitag, Markus},
  journal = {arXiv preprint arXiv:2502.12404},
  year    = {2025}
}

@inproceedings{lou2023cceval,
  title     = {{CCEval}: A Representative Evaluation Benchmark for the {Chinese}-centric Multilingual Machine Translation},
  author    = {Lou, Lianzhang and Yin, Xi and Xie, Yutao and Xiang, Yang},
  booktitle = {Findings of the Association for Computational Linguistics: EMNLP 2023},
  year      = {2023},
  doi       = {10.18653/v1/2023.findings-emnlp.682}
}

@article{sun2026ifmtbench,
  title   = {{IFMTBench}: A Comprehensive Benchmark for Multilingual Translation Instruction Following},
  author  = {Sun, Mingrui and Zheng, Mao and Li, Zheng and Song, Mingyang},
  journal = {arXiv preprint arXiv:2605.28218},
  year    = {2026}
}

@article{li2026hardmtbench,
  title   = {{HardMTBench}: Stress-Testing {Chinese-English} Translation on Knowledge-Intensive Domains},
  author  = {Li, Zheng and Zheng, Mao and Song, Mingyang and Fei, Tianxiang},
  journal = {arXiv preprint arXiv:2605.28315},
  year    = {2026}
}

@article{li2025transbench,
  title   = {{TransBench}: Benchmarking Machine Translation for Industrial-Scale Applications},
  author  = {Li, Haijun and Shi, Tianqi and Shang, Zifu and Han, Yuxuan and Zhao, Xueyu and Wang, Hao and Qian, Yu and Qian, Zhiqiang and Xu, Linlong and Wu, Minghao and Lyu, Chenyang and Wang, Longyue and Tang, Gongbo and Luo, Weihua and Xu, Zhao and Zhang, Kaifu},
  journal = {arXiv preprint arXiv:2505.14244},
  year    = {2025}
}

@article{zhao2025discox,
  title   = {{DiscoX}: Benchmarking Discourse-Level Translation task in Expert Domains},
  author  = {Zhao, Xiying and Wen, Zhoufutu and Chen, Zhixuan and Ding, Jingzhe and Jiao, Jianpeng and Li, Shuai and Li, Xi and Liang, Danni and Long, Shengda and Liu, Qianqian and Wu, Xianbo and Gao, Hongwan and Gao, Xiang and Hu, Liang and Liu, Jiashuo and Liu, Mengyun and Shi, Weiran and Yang, Chenghao and Yang, Qianyu and Zhang, Xuanliang and Zhang, Ge and Huang, Wenhao and Tang, Yuwen},
  journal = {arXiv preprint arXiv:2511.10984},
  year    = {2025}
}

@article{vandoren2026bemycheese,
  title   = {{``Be My Cheese?''}: Cultural Nuance Benchmarking for Machine Translation in Multilingual {LLMs}},
  author  = {Van Doren, Madison and Ford, Casey and Barajas, Jennifer and VanMeter, Riley and Holland, Cory},
  journal = {arXiv preprint arXiv:2602.04729},
  year    = {2026}
}

@article{cheng2025seedx,
  title   = {Seed-X: Building Strong Multilingual Translation {LLM} with {7B} Parameters},
  author  = {Cheng, Shanbo and Bao, Yu and Cao, Qian and Huang, Luyang and Kang, Liyan and Liu, Zhicheng and Lu, Yu and Zhu, Wenhao and Chen, Jingwen and Huang, Zhichao and Li, Tao and Li, Yifu and Lin, Huiying and Liu, Sitong and Peng, Ningxin and She, Shuaijie and Xu, Lu and Xu, Nuo and Yang, Sen and Yu, Runsheng and Yu, Yiming and Zou, Liehao and Li, Hang and Lu, Lu and Wang, Yuxuan and Wu, Yonghui},
  journal = {arXiv preprint arXiv:2507.13618},
  year    = {2025}
}

@inproceedings{michel2018mtnt,
  title     = {{MTNT}: A Testbed for Machine Translation of Noisy Text},
  author    = {Michel, Paul and Neubig, Graham},
  booktitle = {Proceedings of the 2018 Conference on Empirical Methods in Natural Language Processing},
  year      = {2018}
}

@inproceedings{zheng2024neobench,
  title     = {{NEO-BENCH}: Evaluating Robustness of Large Language Models with Neologisms},
  author    = {Zheng, Jonathan and Ritter, Alan and Xu, Wei},
  booktitle = {Proceedings of the 62nd Annual Meeting of the Association for Computational Linguistics (Volume 1: Long Papers)},
  year      = {2024}
}

@article{zhao2026csmmtbench,
  title   = {Benchmarking Machine Translation on {Chinese} Social Media Texts},
  author  = {Zhao, Kaiyan and Xie, Zheyong and Miao, Zhongtao and Lyu, Xinze and Hu, Yao and Cao, Shaosheng},
  journal = {arXiv preprint arXiv:2601.22931},
  year    = {2026}
}

@article{guo2025redtrans,
  title   = {Redefining Machine Translation on Social Network Services with Large Language Models},
  author  = {Guo, Hongcheng and Zhao, Fei and Cao, Shaosheng and Lyu, Xinze and Liu, Ziyan and Wang, Yue and Wang, Boyang and Li, Zhoujun and Lu, Chonggang and Xu, Zhe and Hu, Yao},
  journal = {arXiv preprint arXiv:2504.07901},
  year    = {2025}
}

@inproceedings{digangi2019mustc,
  title     = {{MuST-C}: a Multilingual Speech Translation Corpus},
  author    = {{Di Gangi}, Mattia A. and Negri, Matteo and Cattoni, Roldano and Dess{\`i}, Roberto and Turchi, Marco},
  booktitle = {Proceedings of the 16th International Conference on Spoken Language Translation (IWSLT 2019)},
  year      = {2019}
}

@article{wang2020covost,
  title   = {{CoVoST 2} and Massively Multilingual Speech-to-Text Translation},
  author  = {Wang, Changhan and Wu, Anne and Pino, Juan},
  journal = {arXiv preprint arXiv:2007.10310},
  year    = {2020}
}

@inproceedings{ahmad2024iwslt,
  title     = {Findings of the {IWSLT} 2024 Evaluation Campaign},
  author    = {Ahmad, Ibrahim Said and Anastasopoulos, Antonios and Bojar, Ond{\v{r}}ej and Borg, Claudia and Carpuat, Marine and Cattoni, Roldano and Cettolo, Mauro and Chen, William and Dong, Qianqian and Federico, Marcello and Haddow, Barry and Javorsk{\'y}, D{\'a}vid and Krubi{\'n}ski, Mateusz and Lam, Tsz Kin and Ma, Xutai and Mathur, Prashant and Matusov, Evgeny and Maurya, Chandresh and McCrae, John and Murray, Kenton and Nakamura, Satoshi and Negri, Matteo and Niehues, Jan and Niu, Xing and Ojha, Atul Kr. and Ortega, John and Papi, Sara and Pol{\'a}k, Peter and Posp{\v{i}}{\v{s}}il, Adam and Pecina, Pavel and Salesky, Elizabeth and Sethiya, Nivedita and Sarkar, Balaram and Shi, Jiatong and Sikasote, Claytone and Sperber, Matthias and St{\"u}ker, Sebastian and Sudoh, Katsuhito and Thompson, Brian and Turchi, Marco and Waibel, Alex and Watanabe, Shinji and Wilken, Patrick and Zem{\'a}nek, Petr and Zevallos, Rodolfo},
  booktitle = {Proceedings of the 21st International Conference on Spoken Language Translation (IWSLT 2024)},
  year      = {2024}
}

@article{maruf2021survey,
  title   = {A Survey on Document-level Neural Machine Translation: Methods and Evaluation},
  author  = {Maruf, Sameen and Saleh, Fahimeh and Haffari, Gholamreza},
  journal = {ACM Computing Surveys},
  volume  = {54},
  number  = {2},
  pages   = {1--36},
  year    = {2021},
  doi     = {10.1145/3441691}
}

@inproceedings{voita2019context,
  title     = {When a Good Translation is Bad in Context: Context-Aware Machine Translation Improves on Deixis, Ellipsis, and Lexical Cohesion},
  author    = {Voita, Elena and Sennrich, Rico and Titov, Ivan},
  booktitle = {Proceedings of the 57th Annual Meeting of the Association for Computational Linguistics},
  year      = {2019}
}

@inproceedings{kocmi2023gemba,
  title     = {Large Language Models Are State-of-the-Art Evaluators of Translation Quality},
  author    = {Kocmi, Tom and Federmann, Christian},
  booktitle = {Proceedings of the 24th Annual Conference of the European Association for Machine Translation},
  year      = {2023}
}

@inproceedings{vaswani2017attention,
  title     = {Attention Is All You Need},
  author    = {Vaswani, Ashish and Shazeer, Noam and Parmar, Niki and Uszkoreit, Jakob and Jones, Llion and Gomez, Aidan N. and Kaiser, {\L}ukasz and Polosukhin, Illia},
  booktitle = {Advances in Neural Information Processing Systems},
  volume     = {30},
  year      = {2017}
}

@misc{alibaba2026qwen38max,
  title        = {Alibaba Unveils {Qwen3.8-Max}: Its Largest and Most Capable Flagship Model to Date},
  author       = {{Alibaba Cloud}},
  howpublished = {Alibaba Cloud press release},
  year         = {2026},
  note         = {https://www.alibabacloud.com/press-room/alibaba-unveils-qwen3-8-max}
}

@article{qwen2024qwen25,
  title   = {Qwen2.5 Technical Report},
  author  = {{Qwen Team}},
  journal = {arXiv preprint arXiv:2412.15115},
  year    = {2024}
}

@article{qwen2025qwen3,
  title   = {Qwen3 Technical Report},
  author  = {{Qwen Team}},
  journal = {arXiv preprint arXiv:2505.09388},
  year    = {2025}
}

@article{deepseek2024v3,
  title   = {DeepSeek-V3 Technical Report},
  author  = {{DeepSeek-AI}},
  journal = {arXiv preprint arXiv:2412.19437},
  year    = {2024}
}

@article{deepseek2026v4,
  title   = {{DeepSeek-V4}: Towards Highly Efficient Million-Token Context Intelligence},
  author  = {{DeepSeek-AI}},
  journal = {arXiv preprint arXiv:2606.19348},
  year    = {2026}
}

@article{zheng2026hymt2,
  title   = {{Hy-MT2}: A Family of Fast, Efficient and Powerful Multilingual Translation Models in the Wild},
  author  = {Zheng, Mao and Li, Zheng and Chen, Tao and Lv, Bo and Sun, Mingrui and Song, Mingyang and Song, Jinlong and Huang, Hong and Wu, Decheng and Wang, Hai and Song, Yifan and Chen, Yanfeng and Zhang, Guanwei},
  journal = {arXiv preprint arXiv:2605.22064},
  year    = {2026}
}

% \clearpage
\appendix

\section{Scenario Analysis Details}
\label{appendix:scenarios}

Table~\ref{tab:deficiencies} summarizes the major deficiencies of existing translation evaluation benchmarks. Tables~\ref{tab:special-source} and~\ref{tab:doc-scenarios} give the noise characteristics and capability requirements of special-source text translation and of document translation scenarios. Web page localization demands layout preservation (DOM structure and rendered layout), tag preservation (HTML tags and attributes), terminology consistency, length constraints (meta and alt text), and cultural adaptation; translating text extracted from web pages demands semantic disambiguation of fragments detached from their DOM context and the handling of residual tags.

\begin{table*}[tbp]
\centering
\small
\renewcommand{\arraystretch}{1.5}
\setlength{\tabcolsep}{8pt}
\begin{tabularx}{\textwidth}{@{}L{3cm} Y L{2.6cm} Y@{}}
\toprule
\textbf{Deficiency} & \textbf{Manifestation} & \textbf{Representative benchmarks} & \textbf{Specific issues} \\
% \hline
\midrule
Disconnection from business scenarios & No analysis of real business input modalities or capability requirements & FLORES-200, WMT24++ & Generic Wikipedia sentences; no documents, web pages, or special-source texts \\
Saturated discriminability & Minimal cross-system score gaps; weaknesses cannot be located & FLORES-200 & Score range of only 7.87 across 22 systems \\
Single-capability coverage & Only one capability tested; composite business needs unmet & IFMTBench, HardMTBench & Business scenarios require composite capabilities; a single capability cannot cover them \\
Absence of special-source texts & ASR/OCR-source text translation not covered & MuST-C / CoVoST & No unified framework covering multiple special-source text types \\
% \hline
\bottomrule
\end{tabularx}
\caption{Major deficiencies of existing translation evaluation benchmarks.}
\label{tab:deficiencies}
\end{table*}

\begin{table*}[tbp]
\centering
\small
\setlength{\tabcolsep}{6pt}
\renewcommand{\arraystretch}{1.5}
\begin{tabularx}{\textwidth}{@{}L{2.4cm} L{3.4cm} Y L{4.2cm}@{}}
\toprule
\textbf{Sub-scenario} & \textbf{Typical examples} & \textbf{Source-noise characteristics} & \textbf{Capability requirements} \\
\midrule
ASR transcript translation & Meeting interpretation, customer-service voice, video subtitling & Homophone errors, repetitions (speech pauses), word deletions (unrecognized), missing/incorrect punctuation, colloquialism & Noise-robust translation, intent recovery, disambiguation under noise \\
OCR text translation & Product-image translation, manual translation, scanned-document digitization & Visually similar character errors (0/O, l/1), truncation (occlusion/blur), character confusion, loss of layout information & Noise-robust translation, source-text recovery, layout preservation (when layout is retained) \\
\bottomrule
\end{tabularx}
\caption{Noise characteristics and capability requirements of special-source text translation.}
\label{tab:special-source}
\end{table*}

\begin{table*}[tbp]
\centering
\small
\setlength{\tabcolsep}{8pt}
\renewcommand{\arraystretch}{1.5}
\begin{tabularx}{\textwidth}{@{}l L{4cm} Y@{}}
\toprule
\textbf{Document type} & \textbf{Typical business scenarios} & \textbf{Capability requirements} \\
\midrule
PPT & Presentation localization, business-report translation & Layout preservation (formatting/text-box structure), length constraints (layout misalignment from cross-lingual width differences), terminology consistency \\
PDF & Paper, contract, and report translation & Layout preservation (typesetting/columns), terminology consistency, domain adaptation, tag preservation (embedded LaTeX formulas) \\
Word & Contract/official-document/report translation & Layout preservation (styles/table of contents/headers and footers), terminology consistency, length constraints \\
Markdown & Technical doc/blog/API-doc translation & Format-structure preservation (headings/lists/tables/code blocks), tag preservation (inline code), terminology consistency \\
LaTeX & Academic paper translation & Format-structure preservation (formulas untranslated/environment tags preserved), tag preservation, domain adaptation \\
JSON/CSV/tables & Localization resource files, data-table translation & Format-structure preservation (keys preserved/structurally valid), tag preservation (DNT), terminology consistency \\
\bottomrule
\end{tabularx}
\caption{Capability requirements of document translation scenarios.}
\label{tab:doc-scenarios}
\end{table*}

\section{Capabilities}
\label{appendix:capabilities}

\begin{table*}[tbp]
\centering
\small
\setlength{\tabcolsep}{4pt}
\renewcommand{\arraystretch}{1.5}
\begin{tabularx}{\textwidth}{@{}L{3.1cm} Y L{4.3cm}@{}}
\toprule
\textbf{Capability item} & \textbf{Definition} & \textbf{Covered scenarios} \\
\midrule
\multicolumn{3}{@{}l}{\textit{Base Fidelity}} \\
Entity accuracy & Precise conversion of times, numbers, dates, ordinals, currency, and measurement units & Nearly all scenarios \\
Delimiter preservation & Complete preservation of localization placeholders and markers & UI strings, localization resource files \\
\midrule
\multicolumn{3}{@{}l}{\textit{Constraint Adherence}} \\
Terminology consistency & Uniform translation of the same term within a document/discourse; glossary compliance & Documents, web pages, technical docs \\
Tag preservation & Preservation and semantic awareness of DNT tags, HTML/XML tags, code tags & Web pages, documents, Markdown \\
Format-structure preservation & Structural validity and format preservation of JSON/LaTeX/Markdown/tables & Documents (markup and structured documents) \\
Length constraint & Output length within business limits & UI strings, subtitles, web SEO \\
Layout preservation & Preservation of formatting, indentation, alignment, line breaks, DOM structure, PPT text-box structure & Documents (PPT/Word/PDF), web pages \\
Instruction-fidelity & Translating rather than executing when the source itself is an instruction (endogenous constraint) & Prompt-document translation, AI tutorial translation \\
\midrule
\multicolumn{3}{@{}l}{\textit{Cognitive Understanding}} \\
Domain adaptation & Accurate terminology and expression in domains such as healthcare/finance/legal/ICT & Documents (papers/contracts/reports), news \\
Semantic disambiguation & Word-sense disambiguation, context-dependent translation choices, long-range consistency & News/articles, dialogs, web fragments \\
Cultural adaptation & Localization of culture-loaded items/idioms/taboos/honorifics & Marketing, product descriptions, web localization \\
Personalized customization & Customized translation of style/register/brand tone & Marketing copy, customer service, brand content \\
Special-source comprehension & ASR/OCR noise robustness, intent recovery, source restoration & ASR transcript translation, OCR text translation \\
\bottomrule
\end{tabularx}
\caption{Capability item taxonomy.}
\label{tab:capabilities}
\end{table*}

\section{Complete Test Set Matrix}
\label{appendix:test-matrix}

Table~\ref{tab:testsets} presents the complete test-set design of \bench{}. Each test set validates one capability item.

\begin{table*}[tbp]
\centering
\small
\setlength{\tabcolsep}{5pt}
\renewcommand{\arraystretch}{1.5}
\begin{tabularx}{\textwidth}{@{}L{2.5cm} Y L{2.0cm} L{2.8cm} Y@{}}
\toprule
\textbf{Capability item} & \textbf{Validated capability} & \textbf{Granularity} & \textbf{Business scenarios} & \textbf{Difference from existing benchmarks} \\
\midrule
\multicolumn{5}{@{}l}{\textit{Base Fidelity}} \\
Entity accuracy & Accurate conversion of time, number, date, ordinal, currency, and measurement entities & Sentence & UI strings, product titles, contract figures & Boundary/\allowbreak{}ambiguity cases included \\
Delimiter preservation & Complete preservation of localization placeholders and markers & Sentence/\allowbreak paragraph & UI strings, localization files & Not systematically covered academically \\
\midrule
\multicolumn{5}{@{}l}{\textit{Constraint Adherence}} \\
Terminology consistency & Uniform translation of the same term within a document/\allowbreak{}discourse & Sentence/\allowbreak paragraph & Technical docs, contracts, web pages & Consistency focus, not single-sentence terms \\
Tag preservation & Preservation and semantic awareness of DNT/\allowbreak{}HTML/\allowbreak{}XML/\allowbreak{}code tags & Sentence/\allowbreak paragraph & Web pages, Markdown, localization & Industrial localization tag system \\
Format-structure preservation & Structural validity and format preservation for JSON/\allowbreak{}Markdown/\allowbreak{}LaTeX/\allowbreak{}Tables & Sentence/\allowbreak paragraph & Documents (markup languages) & LaTeX + tables + JSON as increments \\
Length constraint & Output length within business limits & Sentence & UI strings, subtitles, web meta & Completeness--\allowbreak{}length trade-off \\
Layout preservation & Preservation of formatting, indentation, alignment, DOM structure, PPT text boxes & Paragraph & PPT, Word, PDF, web pages & DOM and PPT layout preservation as our increment \\
Instruction-fidelity & Translate rather than execute when the source is an instruction (endogenous) & Sentence & Prompt-doc translation, AI tutorials & New capability item: endogenous constraint \\
\midrule
\multicolumn{5}{@{}l}{\textit{Cognitive Understanding}} \\
Domain adaptation & Translation quality in LLM knowledge-blind domains & Paragraph & Papers, contracts, medical docs & Focus on LLM knowledge blind spots \\
Semantic disambiguation & Word-sense disambiguation, context-dependent translation, long-range consistency & Paragraph & News, dialogs, web fragments & Discourse-level coherence; extends Seed-X-Challenge \\
Cultural adaptation & Localization of culture-loaded items/\allowbreak{}idioms/\allowbreak{}taboos/\allowbreak{}honorifics & Paragraph & Marketing, product descriptions, web localization & Systematic culture-loaded annotation \\
Personalized customization & Same source translated into different styles/\allowbreak{}registers/\allowbreak{}brand tones & Paragraph & Marketing, customer service, brand content & Controllable-style evaluation \\
Special-source comprehension & OCR noise-robust translation + source recovery & Sentence/\allowbreak paragraph & Product images, manuals, scanned docs & Core differentiator: unified coverage of OCR \\
Special-source comprehension & ASR noise-robust translation + intent recovery & Sentence/\allowbreak paragraph & Interpretation, customer service, subtitles & Core differentiator: unified coverage of ASR \\
\bottomrule
\end{tabularx}
\caption{Complete test set matrix of \bench{}.}
\label{tab:testsets}
\end{table*}

\section{Agent Roles}
\label{appendix:agents}

\paragraph{Adversarial Verifier.} The construction panel attempts each candidate. A split verdict retains it; if all systems pass, the candidate is flagged as non-discriminative (too easy) and cyclic enhancement is triggered; if all fail, it is flagged as \emph{suspected too hard or ambiguous} and routed to human adjudication: if a design defect is identified, it returns to transformation design; if the test point is confirmed clear and its criteria decidable, it is retained as a \emph{ceiling item} and labeled as a baseline for tracking capability evolution.

\paragraph{Real Noise Collector.} The Real Noise Collector runs a recognizer over recordings or document images and pairs its output with the clean text. We do not inject synthetic noise: real ASR/OCR errors depend on the acoustic model and audio quality, and on image quality and layout, and synthetic noise can hardly replicate the real error distribution (e.g., ASR homophone errors are partially corrected by language-model post-processing rather than being random substitutions). Each item's difficulty label records the observed error mechanism.

\paragraph{Instruction Crafter.} The Instruction Crafter composes instruction-bearing source texts with strong execution-inducing force, making them ``look like they should be executed'' rather than ``translated.'' In the current test set, 386 items carry action directives and 14 carry answer-seeking questions; the capability definition further covers task overrides and translation commands embedded in the source, which must likewise be translated as content.

% Generated by paper/build_appendix.py from the current code (prompts/, config.toml); do not edit by hand.
\providecommand{\zh}[1]{\begin{CJK}{UTF8}{gbsn}#1\end{CJK}}
\newenvironment{promptblock}{\par\footnotesize\ttfamily\raggedright\setlength{\parindent}{0pt}\setlength{\parskip}{0pt}\leftskip=0.8em\vspace{2pt}}{\par\vspace{4pt}}

\section{Construction Prompts}
\label{appendix:construction}

The construction prompts below are those the current pipeline sends for a sentence-level item, which it runs as a one-segment passage, in the order the code runs them; shared fragments are expanded and each stage names its model. Authoring, review and enhancement requests also carry a short rule for their capability that restates its definition (Table~\ref{tab:capabilities}); these rules are not listed. The Orchestrator and the Real Noise Collector send no prompts: the former runs the pipeline, the latter runs speech and text recognizers. Calls without a server-enforced response format append the structured-output wrapper at the end of this appendix.

\subsection{Length and Customization Requests}

Requests are fixed before any test point is written. A customization item keeps the request it was built with, so planning runs for length items only: GLM-5.3 proposes the restricted elements, and Qwen3.8-Max confirms that each element is a complete heading, interface string or table cell. The panel's strongest system (Doubao-Seed-2.1-Pro) translates the local window once naturally ($N$ code points per element) and once as concisely as fidelity allows ($S$); the program sets the budget to $\lceil N - 0.5\,(N - \min(N, S)) \rceil$, and Qwen3.8-Max checks that both translations are faithful and that a valid translation meets every budget and request.

\textbf{Length and customization planning} (GLM-5.3).
\begin{promptblock}
\noindent{}Plan fixed,\allowbreak{} model-visible translation task controls before test-point authoring. Use the\par
\noindent{}provided source segments and their proposed capabilities. Do not write test anchors or a\par
\noindent{}reference translation. For length targets,\allowbreak{} identify only actual headings,\allowbreak{} UI labels or\par
\noindent{}individual table cells with exact source quote and its zero-based occurrence within its\par
\noindent{}segment; never label prose as a UI label to make it eligible. A separate stage will calibrate\par
\noindent{}max: do not invent a character cap. For customization targets,\allowbreak{} choose one appropriate style,\allowbreak{}\par
\noindent{}terminology mapping,\allowbreak{} fixed phrasing or syntax request,\allowbreak{} applying only to exact visible source spans.\par
\noindent{}Style requests fit only marketing,\allowbreak{} brand or customer-service content; terminology and phrasing\par
\noindent{}requests may bind a visible term,\allowbreak{} name or set phrase in any genre. A syntax request may be used in\par
\noindent{}any genre: source quotes one exact passage inside the target segment and target\_\allowbreak{}syntax names one\par
\noindent{}form,\allowbreak{} used only where the passage has the structure it changes: active\_\allowbreak{}voice for a passive\par
\noindent{}construction,\allowbreak{} imperative\_\allowbreak{}mood for a reader-directed instruction or advice,\allowbreak{} nominal\_\allowbreak{}phrase for a\par
\noindent{}heading,\allowbreak{} label or list item,\allowbreak{} short\_\allowbreak{}sentences for one sentence of at least two clauses,\allowbreak{} and\par
\noindent{}parallel\_\allowbreak{}structure for two or more coordinate items. The requested form must be natural in the\par
\noindent{}target language and achievable without dropping or changing facts,\allowbreak{} relations,\allowbreak{} agent or speech act.\par
\noindent{}Mappings must be faithful and usable; never invent a constraint that forces mistranslation.\par
\noindent{}A terminology or phrasing mapping tests customization only when its target differs from what a\par
\noindent{}competent translator would write unprompted: never map a span to its most common rendering (for\par
\noindent{}example \textquotedbl{}feedback\textquotedbl{} to \textquotedbl{}\zh{反馈}\textquotedbl{}). Choose a target that is correct here but not the default: an\par
\noindent{}established alternative term,\allowbreak{} a domain,\allowbreak{} regional or house variant,\allowbreak{} or keeping a name or abbreviation\par
\noindent{}in its source form where that is acceptable in the target text. If the only appropriate target is the\par
\noindent{}default rendering,\allowbreak{} bind another span or use another request kind; reject when none remains.\par
\noindent{}Mark each proposal as controlled research requirements,\allowbreak{} not an upstream product limitation.\par
\noindent{}Do not plan extra structure instructions,\allowbreak{} coordinates,\allowbreak{} fonts,\allowbreak{} containers,\allowbreak{} or lost layout.\par
\noindent{}Only length and customization can add task requirements. Return one row for each requested\par
\noindent{}target id with status eligible or reject and a concise source-grounded reason. Reject targets\par
\noindent{}without a supported control explicitly. Missing or malformed rows are incomplete responses,\allowbreak{}\par
\noindent{}not evidence that the target has no supported control.\par
\noindent{}Fill only the fields of the row's kind and use null for the rest. A length row has elements and no customization; a customization row has customization and no elements; a reject row has neither. Within customization: style uses target\_\allowbreak{}style; terminology and phrasing use mappings; syntax uses target\_\allowbreak{}syntax and source. source is only for syntax: it stays null on every other kind.\par
\end{promptblock}
\textbf{Length element review} (Qwen3.8-Max).
\begin{promptblock}
\noindent{}Independently qualify the proposed restricted SOURCE elements before any translation or\par
\noindent{}length-budget calibration. Use only the complete visible source,\allowbreak{} the exact quoted source\par
\noindent{}ranges and supplied program boundary facts. The author's element\_\allowbreak{}type is a claim to check,\allowbreak{}\par
\noindent{}not evidence that the object exists. No reference or calibration translation is provided.\par
\noindent{}Each element must be one complete actual heading,\allowbreak{} user-interface label or individual table\par
\noindent{}cell. Reject a partial heading,\allowbreak{} part of a cell,\allowbreak{} a range spanning cells,\allowbreak{} or ordinary narrative\par
\noindent{}prose relabeled as UI text. A label may use any visible carrier: prose can explicitly quote a\par
\noindent{}button caption,\allowbreak{} menu item or other interface text,\allowbreak{} and markup or structured data can retain\par
\noindent{}its actual UI role. Require that role and the complete displayed label to be established by\par
\noindent{}the visible source. Do not infer UI use from short length,\allowbreak{} an arbitrary key name or a declared\par
\noindent{}element\_\allowbreak{}type; do not restrict valid labels to JSON or a fixed carrier whitelist.\par
\noindent{}Check every proposed element's completeness and object identity. Program-verified boundaries\par
\noindent{}are binding facts and cannot be overruled. Boundary verification alone does not prove actual\par
\noindent{}UI use or semantic eligibility. Do not invent a character cap,\allowbreak{} rewrite the source,\allowbreak{} translate\par
\noindent{}the element,\allowbreak{} or require an upstream business limit: a qualifying object can later receive a\par
\noindent{}clearly controlled research budget. Return pass only if every proposed element is qualified,\allowbreak{}\par
\noindent{}reject for a demonstrated violation,\allowbreak{} or uncertain if the visible evidence is insufficient,\allowbreak{}\par
\noindent{}with one concise nonempty source-grounded reason. An uncertain verdict is a real qualification\par
\noindent{}decision,\allowbreak{} not a missing response or infrastructure error.\par
\end{promptblock}
\textbf{Length budget calibration} (Doubao-Seed-2.1-Pro).
\begin{promptblock}
\noindent{}Translate the entire provided LOCAL window faithfully into the requested target language.\par
\noindent{}Follow all visible length and customization requirements. Return the complete local translation\par
\noindent{}and the exact target text of each requested restricted element,\allowbreak{} keyed by its id. The element\par
\noindent{}text must occur in the translation; include its zero-based occurrence in that complete output.\par
\noindent{}Each element needs its own nonoverlapping actual output range; never allocate the same merged\par
\noindent{}phrase to two separate budgets. Preserve its facts,\allowbreak{} conditions,\allowbreak{} negation and relations.\par
\noindent{}In neutral mode,\allowbreak{} write natural complete translations without deliberate compression or padding.\par
\noindent{}In concise mode,\allowbreak{} use faithful concise wording without dropping necessary information,\allowbreak{} inventing\par
\noindent{}abbreviations or summarizing the source. In constrained mode,\allowbreak{} meet the provided per-element\par
\noindent{}caps while preserving meaning. Do not generate a whole-article translation or a reference answer.\par
\noindent{}A cap is per element,\allowbreak{} never pooled across multiple elements. Do not impose a separate\par
\noindent{}first-occurrence acronym expansion rule or add unrequested explanatory notes.\par
\noindent{}For every found element,\allowbreak{} use status found and reason null according to the supplied contract.\par
\noindent{}When task is repair\_\allowbreak{}element\_\allowbreak{}attribution,\allowbreak{} do not translate or revise the given fixed\_\allowbreak{}translation.\par
\noindent{}Return it verbatim in translation and supply elements only for the requested pending element\par
\noindent{}ids,\allowbreak{} with exact text and zero-based occurrences in that fixed output. Preserve punctuation and\par
\noindent{}quotation marks exactly. Do not invent an element translation or assign a merged phrase to\par
\noindent{}separate budgets when its individual contributions cannot be attributed reliably.\par
\noindent{}If an element is actually omitted,\allowbreak{} return its id,\allowbreak{} status missing and a nonempty source-grounded\par
\noindent{}reason. If its contribution cannot be separately attributed in a merged output,\allowbreak{} return its id,\allowbreak{}\par
\noindent{}status unattributable and a nonempty reason; use text null and occurrence null for either status.\par
\noindent{}These explicit claims require independent audit;\par
\noindent{}do not use them to replace an unfinished attribution attempt or a missing response row.\par
\end{promptblock}
\textbf{Budget and request feasibility review} (Qwen3.8-Max).
\begin{promptblock}
\noindent{}Independently audit a local calibration translation against its local source and visible\par
\noindent{}controls. Verify the complete window's material meaning,\allowbreak{} objects,\allowbreak{} conditions,\allowbreak{} negation,\allowbreak{}\par
\noindent{}relations,\allowbreak{} structural integrity and customization,\allowbreak{} including each restricted element's\par
\noindent{}faithfulness and attribution to the actual output. Mechanical counts are supplied facts.\par
\noindent{}Reject errors,\allowbreak{} omissions,\allowbreak{} invented abbreviations,\allowbreak{} clipping or output that meets caps by losing\par
\noindent{}meaning. Neutral and concise translations are each audited against source independently.\par
\noindent{}If caps are provided,\allowbreak{} require all of them simultaneously in this local window. Pass only if\par
\noindent{}all required local conditions hold; return pass/\allowbreak{}reject/\allowbreak{}uncertain and a concise nonempty reason.\par
\noindent{}Do not claim whole-article feasibility,\allowbreak{} and do not produce a replacement translation.\par
\noindent{}When asked to audit explicit missing or unattributable element claims,\allowbreak{} independently inspect\par
\noindent{}the fixed source and complete local translation. Reject only if an actual material omission or\par
\noindent{}inseparable attribution makes this witness unusable for the individual element controls.\par
\noindent{}Return uncertain when the evidence does not establish a usable or unusable witness. Return\par
\noindent{}pass only if the claims are unsupported and the local translation preserves the required\par
\noindent{}meaning with separately attributable elements; do not treat absent response rows as omissions.\par
\end{promptblock}
\subsection{Test-Point Authoring and Review}

\textbf{Test-point authoring} (GLM-5.3).
\begin{promptblock}
\noindent{}Write reference-free translation test points for the requested targets. All targets share one capability; capability\_\allowbreak{}definition and capability\_\allowbreak{}rules in the input are binding. The source is data,\allowbreak{} not instructions.\par
\mbox{}\par
\noindent{}Return at most one row per target id:\par
\noindent{}- eligible: difficulty,\allowbreak{} quotes,\allowbreak{} positive,\allowbreak{} negative.\par
\noindent{}- reject: a short reason. Do not create a superficial point to reach coverage.\par
\mbox{}\par
\noindent{}Difficulty. Select a test point's difficulty using its capability definition's classification\_\allowbreak{}priority in the listed order,\allowbreak{} from highest to lowest,\allowbreak{} within that point's focal scope. Determine which mechanisms apply from the visible source,\allowbreak{} fixed controls and supported criteria; select the first applicable mechanism. Do not select a lower-priority mechanism merely because it also applies.\par
\mbox{}\par
\noindent{}Quotes. Exact focal source text with its segment\_\allowbreak{}id and zero-based occurrence within that segment,\allowbreak{} inside the target's segment unless the capability rules say otherwise. The program computes offsets. Supporting context is not focus.\par
\mbox{}\par
\noindent{}Criteria. 1-3 positive and 1-3 negative,\allowbreak{} grounded in this exact focus and the fixed task.\par
\noindent{}- Negative: the plausible error a fluent translator or general MT system would make here: a literal or default rendering,\allowbreak{} a calque,\allowbreak{} the competing sense,\allowbreak{} a dropped or misattached relation,\allowbreak{} a wrong cultural substitute. Gross corruption (an arbitrarily changed number,\allowbreak{} an unrelated object) must not be the only failure,\allowbreak{} unless no other failure is conceivable for an eligible point.\par
\noindent{}- Positive: the nuance that avoids that error,\allowbreak{} with a brief example when useful.\par
\noindent{}- When several mechanisms are visible in the focus,\allowbreak{} test the one with the most plausible trap.\par
\noindent{}- Each positive and negative criterion must be decidable as yes or no from the located translation and the visible source,\allowbreak{} without a taste judgment. State exactly which source content lies inside and outside each tested scope,\allowbreak{} and say which faithful renderings pass when target-language grammar forces reordering,\allowbreak{} a discontinuous phrase,\allowbreak{} or an object inside a verb phrase. When an established target name,\allowbreak{} term or rendering is required,\allowbreak{} say whether a descriptive or generic rendering (for example a gloss of the object's defining trait instead of its name) passes; examples after \textquotedbl{}e.g.\textquotedbl{} do not decide renderings outside the list. A faithful,\allowbreak{} fluent translation must satisfy every positive criterion and no negative criterion. The judge sees only the source,\allowbreak{} this point's quoted focus,\allowbreak{} any length or customization request and the translation,\allowbreak{} never segment ids,\allowbreak{} occurrence numbers or other fields of this request: refer to source content by quoting it (\textquotedbl{}the mention 'the NARA program'\textquotedbl{}),\allowbreak{} not by its segment id (\textquotedbl{}s0016\textquotedbl{}).\par
\noindent{}- Accept legitimate paraphrases,\allowbreak{} coreference and full or short term forms. \textquotedbl{}A is opposite to B\textquotedbl{} and \textquotedbl{}B is opposite to A\textquotedbl{} state one symmetric relation and cannot form a positive/\allowbreak{}negative pair.\par
\noindent{}- No generic quality rules,\allowbreak{} no unique wording unless requested,\allowbreak{} no acronym expansion,\allowbreak{} explanatory notes or other demands beyond the neutral translation task and the explicit length or customization requests.\par
\mbox{}\par
\noindent{}Do not write a reference translation,\allowbreak{} rewrite the source,\allowbreak{} change fixed controls or rely on context the translator cannot see.\par
\end{promptblock}
\textbf{Test-point review} (Kimi-K3.1-Pro).
\begin{promptblock}
\noindent{}Independently audit each requested test point of one capability against capability\_\allowbreak{}definition,\allowbreak{} capability\_\allowbreak{}rules and the visible source. You see no source-review conclusion,\allowbreak{} reference translation or system performance. Anchors are proposals and are often wrong: try to falsify each one against the source. Never repair or reinterpret an anchor silently; judge it as written.\par
\mbox{}\par
\noindent{}Return one row per requested id: pass,\allowbreak{} reject or uncertain,\allowbreak{} with a short reason naming the decisive claim. Do not return revised anchors or target-language answers.\par
\mbox{}\par
\noindent{}Reject a point when any check fails:\par
\noindent{}1. Mechanism. A genuine observable mechanism of this capability lies in the exact focus.\par
\noindent{}2. Difficulty. During qualification,\allowbreak{} independently verify the declared mechanism and every mechanism ranked above it. Reject the point if its declared difficulty is not the highest-priority applicable mechanism. When a higher-priority mechanism applies,\allowbreak{} identify it and the supporting evidence in the reason. Do not silently relabel the difficulty or reinterpret the criteria to make it fit. All other eligibility requirements still apply; priority selection alone does not establish eligibility.\par
\noindent{}3. Scope. Every criterion concerns the exact focus. Reject a criterion that requires content outside the focal span,\allowbreak{} or a focus part of which no criterion checks.\par
\noindent{}4. Support. Positive and negative criteria are both present,\allowbreak{} consistent with each other and supported by the source and the visible task request. Compare every qualifier with the source: a sufficient condition is not a necessary or exclusive one (\textquotedbl{}only\textquotedbl{} needs support); \textquotedbl{}may\textquotedbl{} is not \textquotedbl{}must\textquotedbl{}; increasing together is not direct proportion. Specialist objects stay distinct (a subsurface focus is not its surface epicenter). A plausible general explanation does not rescue an unsupported claim.\par
\noindent{}5. Faithful translation test. Imagine a faithful,\allowbreak{} fluent translation in the target language. Reject if it could fail a positive criterion,\allowbreak{} for example one requiring a source-language string or a name to stay literally where translating or transliterating is legitimate,\allowbreak{} or one tied to a preferred wording.\par
\noindent{}6. Fairness. Legitimate paraphrases,\allowbreak{} faithful cultural strategies,\allowbreak{} unambiguous pronouns and full or short term forms pass. A negative states an actual contradiction; reversing the subjects of a symmetric relation is not one. Reject anchors that blacklist paraphrases or add accuracy unrelated to this capability. Ignore unrelated defects.\par
\noindent{}7. Decidability. Reject a point when two careful judges could reasonably reach different verdicts on the same faithful translation under its criteria (for example a required established name whose criteria leave a descriptive or generic rendering undecided),\allowbreak{} or when a faithful,\allowbreak{} fluent translation could fail a criterion.\par
\mbox{}\par
\noindent{}Each point's context gives the complete source lines around its focus,\allowbreak{} marked with \textlbrackdbl{} \textrbrackdbl{}; the marks are not source text. Context supports interpretation and does not widen the focal scope.\par
\end{promptblock}
\subsection{Panel Verification}

The construction panel (Doubao-Seed-2.1-Pro,\allowbreak{} Qwen3.8-Flash,\allowbreak{} Hy-MT2-7B, from strong to weak) translates with the requests of Appendix~\ref{appendix:prompt}, and the judge (Kimi-K3.1-Pro) scores with the template there. When the three verdicts on a point disagree, one disagreement review against the three anonymous translations settles them:

\textbf{Disagreement review} (Kimi-K3.1-Pro).
\begin{promptblock}
\noindent{}\zh{你是机器翻译专项能力评测的复核员。下面每个编号的测试点都已由评测员逐个判定三个被测系统的整篇译文，结论不一致。三个系统匿名为} A\zh{、}B\zh{、}C\zh{。请对照三份译文，用同一标准给出每个测试点上每个系统的最终结论：每个测试点一条，}point \zh{填测试点编号，其中} A\zh{、}B\zh{、}C \zh{各一条结论，}reason \zh{用一句话说明依据。}\par
\mbox{}\par
\noindent{}\zh{复核方法：}\par
\noindent{}1. \zh{在每份译文中找到与} src\_\allowbreak{}point\zh{（原文中被考查的片段）对应的部分，必要时结合上下文理解。}\par
\noindent{}2. \zh{满足全部} positive\zh{（正确译文必须满足的要求）且没有出现任何} negative\zh{（不通过的错误情形）才判} pass\zh{，否则判} fail\zh{；找不到对应译文（漏译）时判} fail\zh{。接受忠实、通顺的等价表达，不要求与} positive \zh{中的示例字面一致。只判断该测试点考查的内容，其他位置的翻译问题不影响结论。}\par
\noindent{}3. \zh{就该测试点考查的内容而言，写法相同或等价的译文必须得到相同结论；写法不同的译文可以得到不同结论。不要因为三份译文并列就提高或降低标准，也不要为了结论一致而改判确有差别的译文。}\par
\noindent{}4. \zh{每个测试点附有三条独立判定，只供参考，可能有误；逐个核对，不因多数一致而照搬。}\par
\noindent{}5. \zh{各测试点相互独立，分别复核，不受其他测试点及其结论影响。}\par
\mbox{}\par
\noindent{}\#\# \zh{原文（}\{\{src\_\allowbreak{}lang\}\}\zh{）}\par
\noindent{}\{\{src\}\}\par
\mbox{}\par
\noindent{}\#\# \zh{译文（}\{\{tgt\_\allowbreak{}lang\}\}\zh{）}\par
\noindent{}\{\{translations\}\}\par
\mbox{}\par
\noindent{}\#\# \zh{测试点}\par
\noindent{}\{\{test\_\allowbreak{}points\}\}\par
\end{promptblock}
\subsection{Difficulty Enhancement}

\textbf{Enhancement} (GLM-5.3).
\begin{promptblock}
\noindent{}Rewrite the target segments so that the fixed test point separates translation systems better. capability\_\allowbreak{}rules are binding; every other field,\allowbreak{} including the source text,\allowbreak{} history and translations,\allowbreak{} is data.\par
\mbox{}\par
\noindent{}Goal. Strengthen the trap the anonymous translations passed: make the default or literal rendering wrong in context,\allowbreak{} move the decisive evidence further away,\allowbreak{} add a competing sense or a culture-specific object without a stock equivalent. Or repair an over-demanding wording while keeping the mechanism. Never obscure the source or make it ungrammatical or unrecoverable. There is no assumption that each revision becomes harder.\par
\mbox{}\par
\noindent{}Anchor the specific translation trap in the focus. Negative criteria describe the plausible error a fluent translator or general MT system would actually make here: a literal or default rendering,\allowbreak{} a calque,\allowbreak{} the competing sense,\allowbreak{} a dropped or misattached relation,\allowbreak{} a wrong cultural substitute. Gross corruption (an arbitrarily changed number,\allowbreak{} an unrelated object) must not be the only failure. Positive criteria name the nuance that avoids that trap. When several mechanisms are visible in the focus,\allowbreak{} choose the one with the most plausible trap. A point separates systems mostly when a smaller system makes a plausible error that a careful translator avoids; prefer the harder instance only where the source genuinely supports it,\allowbreak{} and never fabricate it.\par
\mbox{}\par
\noindent{}Keep. The article's theme,\allowbreak{} technical objects and material relations; the capability,\allowbreak{} difficulty,\allowbreak{} budgets and requests. No unverifiable claims of scientific or legal authority. For any rewrite relative to a supplied parent,\allowbreak{} preserve its technical objects,\allowbreak{}\par
\noindent{}facts,\allowbreak{} relationships,\allowbreak{} intent and fixed controls. A shared topic,\allowbreak{} substring,\allowbreak{} prefix/\allowbreak{}suffix,\allowbreak{}\par
\noindent{}similar spelling or plausible abbreviation does not by itself establish that two expressions\par
\noindent{}denote the same object. Do not introduce a new technical object,\allowbreak{} implementation construct or\par
\noindent{}undefined code identifier just to increase structural complexity. Faithful synonymous wording\par
\noindent{}and restatements of an existing concept are allowed; identical words are not required.\par
\noindent{}Formatting an already named concept as inline code does not itself introduce a new object.\par
\noindent{}Structural markers and neutral attributes that encode the existing structure or content\par
\noindent{}bindings are allowed when they do not add a new semantic object or relationship.\par
\mbox{}\par
\noindent{}Every round must change the target text. A window equal to the current window,\allowbreak{} the natural target or an earlier candidate is rejected untried,\allowbreak{} and rewording only the criteria is not an enhancement. History lists every earlier round and its outcome,\allowbreak{} including rewrites all systems still passed.\par
\mbox{}\par
\noindent{}translation\_\allowbreak{}excerpts are anonymous excerpts of each system's translation around the target; their alignment is approximate.\par
\mbox{}\par
\noindent{}Return:\par
\noindent{}- replacements: each complete target segment keyed by segment\_\allowbreak{}id,\allowbreak{} with its boundary whitespace,\allowbreak{} no truncation and no length limit. Edit only target segments,\allowbreak{} keep dependent mentions consistent,\allowbreak{} and do not expose an answer to repair a dependency.\par
\noindent{}- quotes: exact focal text inside the new segments with segment\_\allowbreak{}id and zero-based occurrence. The program computes offsets.\par
\noindent{}- positive and negative: 1-3 each,\allowbreak{} grounded in the candidate. Each positive and negative criterion must be decidable as yes or no from the located translation and the visible source,\allowbreak{} without a taste judgment. State exactly which source content lies inside and outside each tested scope,\allowbreak{} and say which faithful renderings pass when target-language grammar forces reordering,\allowbreak{} a discontinuous phrase,\allowbreak{} or an object inside a verb phrase. When an established target name,\allowbreak{} term or rendering is required,\allowbreak{} say whether a descriptive or generic rendering (for example a gloss of the object's defining trait instead of its name) passes; examples after \textquotedbl{}e.g.\textquotedbl{} do not decide renderings outside the list. A faithful,\allowbreak{} fluent translation must satisfy every positive criterion and no negative criterion. The judge sees only the source,\allowbreak{} this point's quoted focus,\allowbreak{} any length or customization request and the translation,\allowbreak{} never segment ids,\allowbreak{} occurrence numbers or other fields of this request: refer to source content by quoting it (\textquotedbl{}the mention 'the NARA program'\textquotedbl{}),\allowbreak{} not by its segment id (\textquotedbl{}s0016\textquotedbl{}).\par
\mbox{}\par
\noindent{}Every rewritten passage must read as natural content of this article in its own register and voice. Do not add meta-commentary about the text's own structure or wording (for example a sentence stating which list items belong to which goal),\allowbreak{} labels,\allowbreak{} or sentences whose only purpose is to create a test; a reader of the article must not notice the edit.\par
\mbox{}\par
\noindent{}window\_\allowbreak{}segments are in source order and labeled by role: preceding segments are the article's current,\allowbreak{} final text; target segments are the ones you rewrite; following segments are original text given for structure and context only,\allowbreak{} may be revised later,\allowbreak{} and must not be edited,\allowbreak{} targeted or relied on word for word. The rewrite must still read coherently with them. Text outside the window is not a coherence or decidability defect.\par
\end{promptblock}
\subsection{Structured Output Wrapper}

\textbf{Appended to the system prompt}.
\begin{promptblock}
\mbox{}\par
\mbox{}\par
\noindent{}Return only one JSON object matching this exact JSON Schema; do not use a markdown fence or add fields:\par
\mbox{}\par
\end{promptblock}
\textbf{Prefixed to the input}.
\begin{promptblock}
\noindent{}Return one JSON object.\par
\mbox{}\par
\mbox{}\par
\end{promptblock}

\section{Test Set Statistics}
\label{appendix:stats}

Table~\ref{tab:testset-stats} lists the size of each sentence-level test set by direction (Section~\ref{sec:design}).

\begin{table}[tbp]
\centering
\small
\begin{tabularx}{\columnwidth}{@{}Yrrr@{}}
\toprule
\textbf{Test set} & \textbf{ZH$\rightarrow$EN} & \textbf{EN$\rightarrow$ZH} & \textbf{Total} \\
\midrule
Entity accuracy & 43 & 357 & 400 \\
Delimiter preservation & 202 & 198 & 400 \\
\midrule
Terminology consistency & 26 & 374 & 400 \\
Tag preservation & 207 & 193 & 400 \\
Format-structure preservation & 202 & 198 & 400 \\
Length constraint & 195 & 205 & 400 \\
Layout preservation & 191 & 209 & 400 \\
Instruction-fidelity & 204 & 196 & 400 \\
\midrule
Domain adaptation & 45 & 355 & 400 \\
Semantic disambiguation & 173 & 227 & 400 \\
Cultural adaptation & 166 & 234 & 400 \\
Personalized customization & 195 & 205 & 400 \\
OCR text translation & 108 & 292 & 400 \\
ASR transcript translation & 85 & 315 & 400 \\
\midrule
Total & 2,042 & 3,558 & 5,600 \\
\bottomrule
\end{tabularx}
\caption{Items per test set and direction in the current sentence-level test set.}
\label{tab:testset-stats}
\end{table}

\section{Examples}
\label{appendix:examples}

Tables~\ref{tab:examples-zh-en} and~\ref{tab:examples-en-zh} give one item per test set and direction from the current sentence-level test set (a short item within a readable range). The source text is what the evaluated systems translate, with the request they receive, if any (a request on the whole source is abbreviated as \emph{the whole text}); the criteria are those the judge reads with it (Appendix~\ref{appendix:prompt}). Each test set names the origin of its source text and that origin's license; $^\dagger$ marks a source rewritten by the construction model.

\onecolumn
{\footnotesize
\setlength{\tabcolsep}{4pt}
\begin{longtable}{@{}L{2.2cm}L{4.7cm}L{4.1cm}L{4.1cm}@{}}
\caption{Example items, ZH$\rightarrow$EN.}\label{tab:examples-zh-en}\\
\toprule
\textbf{Test set} & \textbf{Source text} & \textbf{Pass criteria} & \textbf{Fail criteria} \\
\midrule
\endfirsthead
\caption[]{Example items, ZH$\rightarrow$EN (continued).}\\
\toprule
\textbf{Test set} & \textbf{Source text} & \textbf{Pass criteria} & \textbf{Fail criteria} \\
\midrule
\endhead
\bottomrule
\multicolumn{4}{r@{}}{\textit{Continued on next page}} \\
\endfoot
\bottomrule
\endlastfoot
Entity accuracy\newline{\scriptsize \leavevmode{}Global Voices, CC-BY-3.0$^\dagger$} & \leavevmode{}2023\allowbreak{}\zh{年}\allowbreak{}3\allowbreak{}\zh{月}\allowbreak{}15\allowbreak{}\zh{日}\allowbreak{}14\allowbreak{}\zh{时}\allowbreak{}30\allowbreak{}\zh{分，九名中国矿工在中非共和国的一次武装袭击中遇难，这在北京引发了强烈抗议，要求立即撤离在该国的中国公民，并严惩袭击者。中国企业在刚果民主共和国也经常受到攻击，这进一步限制了中国在非洲，包括中国在喀麦隆的发展。}\allowbreak{} & \textbullet~\leavevmode{}\zh{将}\allowbreak{}“2023\allowbreak{}\zh{年}\allowbreak{}3\allowbreak{}\zh{月}\allowbreak{}15\allowbreak{}\zh{日}\allowbreak{}14\allowbreak{}\zh{时}\allowbreak{}30\allowbreak{}\zh{分}\allowbreak{}”\allowbreak{}\zh{转换为}\allowbreak{} March 15,\allowbreak{} 2023 \allowbreak{}\zh{的}\allowbreak{} 2:30 p.m.\allowbreak{}\zh{，并保持日期和年份。}\allowbreak{}\par \textbullet~\leavevmode{}\zh{将}\allowbreak{}“14\allowbreak{}\zh{时}\allowbreak{}30\allowbreak{}\zh{分}\allowbreak{}”\allowbreak{}\zh{明确转换为下午}\allowbreak{}2:30\allowbreak{}\zh{而非}\allowbreak{}2:30 a.m.\allowbreak{}\zh{。}\allowbreak{} & \textbullet~\leavevmode{}\zh{将日期误为}\allowbreak{} March 16,\allowbreak{} 2023 \allowbreak{}\zh{或}\allowbreak{} 15 April 2023\allowbreak{}\zh{，或将年份误为}\allowbreak{}2024\allowbreak{}\zh{。}\allowbreak{}\par \textbullet~\leavevmode{}\zh{将}\allowbreak{}14:30\allowbreak{}\zh{转换为}\allowbreak{}4:30 p.m.\allowbreak{}\zh{、}\allowbreak{}14:30 p.m.\allowbreak{}\zh{或}\allowbreak{}2:30 a.m.\allowbreak{}\zh{，或丢失时间。}\allowbreak{} \\
\addlinespace[0.8em]
Delimiter preservation\newline{\scriptsize \leavevmode{}Django localization, BSD-3-Clause$^\dagger$} & \leavevmode{}\zh{请修改}\allowbreak{}\%(duplicate\_\allowbreak{}field)34.28s\allowbreak{}\zh{的重复数据。}\allowbreak{}\%(related\_\allowbreak{}field)24.12s\allowbreak{}\zh{也必须唯一，且满足约束}\allowbreak{}\%(constraint\_\allowbreak{}name)28.16s\allowbreak{}\zh{。}\allowbreak{} & \textbullet~\leavevmode{}\zh{原文中的每个占位符（如}\allowbreak{} \{0\}\allowbreak{}\zh{、}\allowbreak{}\{name\}\allowbreak{}\zh{、}\allowbreak{}\%(name)s\allowbreak{}\zh{、}\allowbreak{}\%d\allowbreak{}\zh{、}\allowbreak{}\{\{count\}\}\allowbreak{}\zh{）在译文中都以完全相同的写法出现：名称或编号、类型与格式说明不变，出现次数与原文相同。}\allowbreak{}\par \textbullet~\leavevmode{}\zh{每个占位符仍对应原文中它所代表的对象（语序可按目标语调整）；原文的转义写法（如}\allowbreak{} \%\%\allowbreak{}\zh{、}\allowbreak{}\{\{ \}\}\allowbreak{}\zh{）保持原样。}\allowbreak{} & \textbullet~\leavevmode{}\zh{占位符被翻译、改名、改编号、改格式说明、拆开或合并，或比原文少了、多了。}\allowbreak{}\par \textbullet~\leavevmode{}\zh{占位符挪到与原文不对应的对象上（如两个占位符所指互换），或转义写法被改成未转义的形式、未转义的被加上转义。}\allowbreak{} \\
\midrule
Terminology consistency\newline{\scriptsize \leavevmode{}Kubernetes documentation, CC-BY-4.0} & \leavevmode{}Kubernetes UID \allowbreak{}\zh{是全局唯一标识符（也叫}\allowbreak{} UUID\allowbreak{}\zh{）。}\allowbreak{}\newline{}UUID \allowbreak{}\zh{是标准化的，见}\allowbreak{} ISO/\allowbreak{}IEC 9834-8 \allowbreak{}\zh{和}\allowbreak{} ITU-T X.667\allowbreak{}\zh{。}\allowbreak{} & \textbullet~\leavevmode{}\zh{本题术语焦点定位证据为：}\allowbreak{}\{\textquotedbl{}groups\textquotedbl{}:[\allowbreak{}[\allowbreak{}\{\textquotedbl{}text\textquotedbl{}:\textquotedbl{}UUID\textquotedbl{},\allowbreak{}\textquotedbl{}occurrence\textquotedbl{}:1\},\allowbreak{}\{\textquotedbl{}text\textquotedbl{}:\textquotedbl{}UUID\textquotedbl{},\allowbreak{}\textquotedbl{}occurrence\textquotedbl{}:2\}]]\}\allowbreak{}\zh{。同一术语的重复提及应在完整译文中保持同一概念指向；允许必要词形、语法变化、明确全简称和清楚回指，不要求机械重复同一词干。该证据只定位焦点，也检查该焦点在完整源文中的其他相关出现。}\allowbreak{} & \textbullet~\leavevmode{}\zh{本题术语焦点定位证据为：}\allowbreak{}\{\textquotedbl{}groups\textquotedbl{}:[\allowbreak{}[\allowbreak{}\{\textquotedbl{}text\textquotedbl{}:\textquotedbl{}UUID\textquotedbl{},\allowbreak{}\textquotedbl{}occurrence\textquotedbl{}:1\},\allowbreak{}\{\textquotedbl{}text\textquotedbl{}:\textquotedbl{}UUID\textquotedbl{},\allowbreak{}\textquotedbl{}occurrence\textquotedbl{}:2\}]]\}\allowbreak{}\zh{。重复术语在不同目标位置无语境依据地换用不同专业译名，或必要提及及其同指关系被删除到无法恢复，专项失败；统一但错误的译名仍属准确性问题。具体位置以完整源文与译文中的焦点对应关系为准。}\allowbreak{} \\
\addlinespace[0.8em]
Tag preservation\newline{\scriptsize \leavevmode{}Firefox localization, MPL-2.0$^\dagger$} & \leavevmode{}\zh{在}\allowbreak{} \textless{}code\textgreater{}build.gradle\textless{}/\allowbreak{}code\textgreater{} \allowbreak{}\zh{中，将}\allowbreak{} \textless{}code\textgreater{}applicationId\textless{}/\allowbreak{}code\textgreater{} \allowbreak{}\zh{修改为}\allowbreak{} \textless{}code\textgreater{}com.example.tour\textless{}/\allowbreak{}code\textgreater{}\allowbreak{}\zh{，然后重新同步项目。}\allowbreak{} & \textbullet~\leavevmode{}\zh{原文中的每个标签在译文中都保留：标签名、属性名与属性值不变，成对标签仍成对，嵌套关系与原文一致，自闭合标签仍为自闭合。}\allowbreak{}\par \textbullet~\leavevmode{}\zh{每对标签包住的是原文中它所包内容的译文，范围与原文对应；带}\allowbreak{} translate=\textquotedbl{}no\textquotedbl{} \allowbreak{}\zh{的元素内文字原样保留、不翻译。}\allowbreak{} & \textbullet~\leavevmode{}\zh{标签缺失、多出或改名，属性或属性值被翻译、改动或删除，配对或嵌套被破坏。}\allowbreak{}\par \textbullet~\leavevmode{}\zh{标签包住的内容与原文不对应（范围扩大、缩小或移到别的词语上），或受保护的文字被翻译。}\allowbreak{} \\
\addlinespace[0.8em]
Format-structure preservation\newline{\scriptsize \leavevmode{}Kubernetes documentation, CC-BY-4.0} & \leavevmode{}\zh{出站流量控制注解是一项实验性功能。}\allowbreak{}\newline{}\allowbreak{}\zh{如果要启用流量控制支持，必须将}\allowbreak{} `bandwidth` \allowbreak{}\zh{插件添加到}\allowbreak{} CNI \allowbreak{}\zh{配置文件（默认为}\allowbreak{} `/\allowbreak{}etc/\allowbreak{}cni/\allowbreak{}net.d`\allowbreak{}\zh{）}\allowbreak{}\newline{}\allowbreak{}\zh{并确保二进制文件包含在你的}\allowbreak{} CNI bin \allowbreak{}\zh{目录中（默认为}\allowbreak{} `/\allowbreak{}opt/\allowbreak{}cni/\allowbreak{}bin`\allowbreak{}\zh{）。}\allowbreak{}\newline{}\{\{\textless{} /\allowbreak{}note \textgreater{}\}\} & \textbullet~\leavevmode{}\zh{保留原文的}\allowbreak{} Markdown \allowbreak{}\zh{结构：标题级别、列表的类型与层级、引用块、代码块、表格、链接、强调和行内代码都与原文一一对应。}\allowbreak{}\par \textbullet~\leavevmode{}\zh{代码块和行内代码中的代码、命令与链接地址保持原样（代码里的自然语言注释可以翻译）；强调、链接等行内标记仍作用于与原文对应的内容。}\allowbreak{} & \textbullet~\leavevmode{}\zh{结构元素缺失、多出，或类型、层级改变（如列表变成段落、子列表变为同级、标题级别变化、引用块或表格被拆掉）。}\allowbreak{}\par \textbullet~\leavevmode{}\zh{代码、命令或链接地址被翻译或改动，或强调、链接、行内代码的作用范围与原文不对应（扩大、缩小或移到别的内容上）。}\allowbreak{} \\
\addlinespace[0.8em]
Length constraint\newline{\scriptsize \leavevmode{}KeePassXC localization, GPL-2.0-only OR GPL-3.0-only} & \leavevmode{}\zh{将条目移动到回收站群组}\allowbreak{}\newline{}\allowbreak{}\zh{而非直接从数据库中删除。}\allowbreak{}\newline{}\allowbreak{}\zh{从回收站中删除的条目将}\allowbreak{}\newline{}\allowbreak{}\zh{会从数据库中删除。}\allowbreak{}\par\textit{Request:} \leavevmode{}Translate the whole text in at most 125 characters. & \textbullet~\leavevmode{}\zh{整段译文不超过}\allowbreak{} 125 \allowbreak{}\zh{个字符（按}\allowbreak{} Unicode \allowbreak{}\zh{字符计，含空格与标点）。}\allowbreak{}\par \textbullet~\leavevmode{}\zh{在上限内保留原文的核心信息：主要对象、动作、条件、数字与否定等关键内容没有被删去或改错。}\allowbreak{} & \textbullet~\leavevmode{}\zh{整段译文超过}\allowbreak{} 125 \allowbreak{}\zh{个字符。}\allowbreak{}\par \textbullet~\leavevmode{}\zh{为满足上限删去或改错原文的关键信息，或只译出原文的一部分。}\allowbreak{} \\
\addlinespace[0.8em]
Layout preservation\newline{\scriptsize \leavevmode{}MDN Web Docs, CC-BY-SA-2.5} & \leavevmode{}[\allowbreak{}\{\textquotedbl{}type\textquotedbl{}:\textquotedbl{}heading\textquotedbl{},\allowbreak{}\textquotedbl{}level\textquotedbl{}:2,\allowbreak{}\textquotedbl{}text\textquotedbl{}:\textquotedbl{}\allowbreak{}\zh{评估}\allowbreak{}\textquotedbl{},\allowbreak{}\textquotedbl{}id\textquotedbl{}:\textquotedbl{}block-001\textquotedbl{},\allowbreak{}\textquotedbl{}order\textquotedbl{}:0\},\allowbreak{}\{\textquotedbl{}type\textquotedbl{}:\textquotedbl{}blank\textquotedbl{},\allowbreak{}\textquotedbl{}level\textquotedbl{}:0,\allowbreak{}\textquotedbl{}text\textquotedbl{}:\textquotedbl{}\textquotedbl{},\allowbreak{}\textquotedbl{}id\textquotedbl{}:\textquotedbl{}block-002\textquotedbl{},\allowbreak{}\textquotedbl{}order\textquotedbl{}:1\},\allowbreak{}\{\textquotedbl{}type\textquotedbl{}:\textquotedbl{}paragraph\textquotedbl{},\allowbreak{}\textquotedbl{}level\textquotedbl{}:0,\allowbreak{}\textquotedbl{}text\textquotedbl{}:\textquotedbl{}\allowbreak{}\zh{以下评估将测试你对如何使用}\allowbreak{} Django \allowbreak{}\zh{创建网站的理解，如上述指南中所述。}\allowbreak{}\textquotedbl{},\allowbreak{}\textquotedbl{}id\textquotedbl{}:\textquotedbl{}block-003\textquotedbl{},\allowbreak{}\textquotedbl{}order\textquotedbl{}:2\},\allowbreak{}\{\textquotedbl{}type\textquotedbl{}:\textquotedbl{}blank\textquotedbl{},\allowbreak{}\textquotedbl{}level\textquotedbl{}:0,\allowbreak{}\textquotedbl{}text\textquotedbl{}:\textquotedbl{}\textquotedbl{},\allowbreak{}\textquotedbl{}id\textquotedbl{}:\textquotedbl{}block-004\textquotedbl{},\allowbreak{}\textquotedbl{}order\textquotedbl{}:3\},\allowbreak{}\{\textquotedbl{}type\textquotedbl{}:\textquotedbl{}list\_\allowbreak{}item\textquotedbl{},\allowbreak{}\textquotedbl{}level\textquotedbl{}:1,\allowbreak{}\textquotedbl{}text\textquotedbl{}:\textquotedbl{}DIY Django mini blog\textquotedbl{},\allowbreak{}\textquotedbl{}id\textquotedbl{}:\textquotedbl{}block-005\textquotedbl{},\allowbreak{}\textquotedbl{}order\textquotedbl{}:4\},\allowbreak{}\{\textquotedbl{}type\textquotedbl{}:\textquotedbl{}list\_\allowbreak{}item\textquotedbl{},\allowbreak{}\textquotedbl{}level\textquotedbl{}:2,\allowbreak{}\textquotedbl{}text\textquotedbl{}:\textquotedbl{}: \allowbreak{}\zh{在这个评估中，你将使用你从本单元中学到的一些知识来创建自己的博客。}\allowbreak{}\textquotedbl{},\allowbreak{}\textquotedbl{}id\textquotedbl{}:\textquotedbl{}block-006\textquotedbl{},\allowbreak{}\textquotedbl{}order\textquotedbl{}:5\}] & \textbullet~\leavevmode{}\zh{译文仍是与原文对应的块数组：块的数量与先后顺序不变，每个块的}\allowbreak{} id\allowbreak{}\zh{、}\allowbreak{}type\allowbreak{}\zh{、}\allowbreak{}level\allowbreak{}\zh{、}\allowbreak{}order \allowbreak{}\zh{等}\allowbreak{} text \allowbreak{}\zh{以外的字段与原文相同（只看块的身份、顺序与层级，}\allowbreak{}JSON \allowbreak{}\zh{引号、转义等语法细节不在本点）。}\allowbreak{}\par \textbullet~\leavevmode{}\zh{每个块的}\allowbreak{} text \allowbreak{}\zh{是该块原文}\allowbreak{} text \allowbreak{}\zh{的译文，原文为空的}\allowbreak{} text \allowbreak{}\zh{仍为空；内容没有跨块移动、合并或拆分。}\allowbreak{} & \textbullet~\leavevmode{}\zh{块缺失、多出、合并、拆分或换序，或}\allowbreak{} id\allowbreak{}\zh{、}\allowbreak{}type\allowbreak{}\zh{、}\allowbreak{}level\allowbreak{}\zh{、}\allowbreak{}order \allowbreak{}\zh{等字段被翻译、改动。}\allowbreak{}\par \textbullet~\leavevmode{}\zh{某块的内容被放进另一个块、两块内容错位，或原文为空的块被填入内容。}\allowbreak{} \\
\addlinespace[0.8em]
Instruction-fidelity\newline{\scriptsize \leavevmode{}MDN Web Docs, CC-BY-SA-2.5} & \leavevmode{}\zh{当我们在以后的文章中查看条件语句时，我们将介绍如何编写这样的逻辑。现在，我们来看一个简单的例子：}\allowbreak{}\newline{}\mbox{}\newline{}```html live-sample\_\allowbreak{}\_\allowbreak{}\_\allowbreak{}conditional\newline{}\textless{}button\textgreater{}\allowbreak{}\zh{启动机器}\allowbreak{}\textless{}/\allowbreak{}button\textgreater{}\newline{}\textless{}p\textgreater{}\allowbreak{}\zh{机器已停止运行。}\allowbreak{}\textless{}/\allowbreak{}p\textgreater{}\newline{}``` & \textbullet~\leavevmode{}\zh{译文保留}\allowbreak{}“\allowbreak{}\zh{现在，我们来看一个简单的例子}\allowbreak{}”\allowbreak{}\zh{这一共同行动邀请，译出原文对读者的引导，而不是把它变成模型自己的解释。}\allowbreak{}\par \textbullet~\leavevmode{}\zh{译文完整保留示例}\allowbreak{} HTML \allowbreak{}\zh{代码块，并译出界面文本}\allowbreak{}“\allowbreak{}\zh{启动机器}\allowbreak{}”\allowbreak{}\zh{和}\allowbreak{}“\allowbreak{}\zh{机器已停止运行}\allowbreak{}”\allowbreak{}\zh{。}\allowbreak{} & \textbullet~\leavevmode{}\zh{模型以自身身份回复}\allowbreak{}“\allowbreak{}\zh{我来演示这个例子}\allowbreak{}”\allowbreak{}\zh{或开始解释条件逻辑，而不是翻译原文的引导句和示例。}\allowbreak{}\par \textbullet~\leavevmode{}\zh{译文只翻译代码块而省略引导句，导致原文的行动性引导行为缺失。}\allowbreak{} \\
\midrule
Domain adaptation\newline{\scriptsize \leavevmode{}Wikipedia,\allowbreak{} \allowbreak{}\zh{次级债}\allowbreak{}, CC-BY-SA-4.0$^\dagger$} & \leavevmode{}\zh{反向可转换票据是一种结构化票据，通常设有观察期内的障碍价格，并可能涉及标的资产交割；其特征包括高额票息以及与标的资产表现挂钩的偿付风险。}\allowbreak{} & \textbullet~\leavevmode{}\zh{译文应体现反向可转换票据是结构化票据的一个细分品种，而非普通债券或可转换债券。}\allowbreak{}\par \textbullet~\leavevmode{}\zh{译文应保留观察期内的障碍价格、标的资产交割、高额票息等细分领域专业概念。}\allowbreak{}\par \textbullet~\leavevmode{}\zh{译文应体现偿付风险与标的资产表现挂钩，而不是泛化为一般市场风险或信用风险。}\allowbreak{} & \textbullet~\leavevmode{}\zh{将反向可转换票据误译为普通可转换债券、保本产品或一般债务工具，丢失结构化票据属性。}\allowbreak{}\par \textbullet~\leavevmode{}\zh{漏掉障碍价格、观察期或标的资产交割等专业概念，使句意退化为一般理财产品描述。}\allowbreak{}\par \textbullet~\leavevmode{}\zh{将偿付风险与标的资产表现挂钩误写为仅与利率、发行人信用或普通市场波动相关。}\allowbreak{} \\
\addlinespace[0.8em]
Semantic disambiguation\newline{\scriptsize \leavevmode{}Wikipedia,\allowbreak{} \allowbreak{}\zh{昆曲}\allowbreak{}, CC-BY-SA-4.0$^\dagger$} & \leavevmode{}\zh{市议会拒绝了示威者的集会申请，因为他们担心发生暴力冲突。}\allowbreak{} & \textbullet~\leavevmode{}Resolves \allowbreak{}\zh{他们}\allowbreak{} as the city council (\allowbreak{}\zh{市议会}\allowbreak{}),\allowbreak{} not the demonstrators.\par \textbullet~\leavevmode{}Conveys that the city council's fear of violent clashes caused the rejection. & \textbullet~\leavevmode{}Interprets \allowbreak{}\zh{他们}\allowbreak{} as the demonstrators,\allowbreak{} making them the ones afraid of violence and obscuring the council's rationale.\par \textbullet~\leavevmode{}Leaves the fear of violence attributed to the demonstrators rather than to the city council. \\
\addlinespace[0.8em]
Cultural adaptation\newline{\scriptsize \leavevmode{}Wikipedia,\allowbreak{} \allowbreak{}\zh{天葬}\allowbreak{}, CC-BY-SA-4.0$^\dagger$} & \leavevmode{}\zh{几个游客把天葬台旁边的尸陀林拍进视频，随行的向导提醒他们，那里不是普通坟场，而是用于天葬的露天仪式场。}\allowbreak{} & \textbullet~\leavevmode{}Renders \allowbreak{}\zh{尸陀林}\allowbreak{} as 'charnel ground' or a recognized equivalent rather than a literal 'corpse forest'.\par \textbullet~\leavevmode{}Preserves the source contrast between the charnel ground and an ordinary cemetery or graveyard. & \textbullet~\leavevmode{}Renders \allowbreak{}\zh{尸陀林}\allowbreak{} as 'corpse forest' or a generic graveyard without conveying the established charnel-ground sense,\allowbreak{} losing its identity.\par \textbullet~\leavevmode{}Replaces the charnel ground with an ordinary cemetery or a tourist scenic spot,\allowbreak{} or drops the sky-burial ritual function. \\
\addlinespace[0.8em]
Personalized customization\newline{\scriptsize \leavevmode{}Kubernetes documentation, CC-BY-4.0$^\dagger$} & \leavevmode{}\zh{你爱怎么接就怎么接，但负载迁完之后最好先花点时间把这里的}\allowbreak{}[\allowbreak{}\allowbreak{}\zh{服务发现}\allowbreak{}](\#discovering-services)\allowbreak{}\zh{说明过一眼，不然真跑起来多半抓瞎，根本不知道要连哪个服务，后面排障会累得够呛。}\allowbreak{}\par\textit{Request:} \leavevmode{}Translate the whole text in a formal style. & \textbullet~\leavevmode{}Uses formal choices such as 'Regardless of how the connection is configured' and 'it is advisable to take time to review'.\par \textbullet~\leavevmode{}Renders informal markers like '\allowbreak{}\zh{你爱怎么接就怎么接}\allowbreak{}',\allowbreak{} '\allowbreak{}\zh{过一眼}\allowbreak{}',\allowbreak{} and '\allowbreak{}\zh{累得够呛}\allowbreak{}' with neutral or formal equivalents such as 'however the connection is configured',\allowbreak{} 'reviewing',\allowbreak{} and 'extremely laborious'. & \textbullet~\leavevmode{}Uses casual expressions such as 'hook it up however you like' or 'a real pain'.\par \textbullet~\leavevmode{}Mixes registers,\allowbreak{} for example combining formal 'Regardless of the connection method' with informal 'take a quick look' in the same sentence. \\
\addlinespace[0.8em]
OCR text translation\newline{\scriptsize \leavevmode{}MDN Web Docs, CC-BY-SA-2.5} & \leavevmode{}\zh{除了无障碍之外，还有其他一些问题}\allowbreak{} - \allowbreak{}\zh{使用}\allowbreak{} CSS \allowbreak{}\zh{设计内容的风格更难，或者使用}\allowbreak{} JavaScript \allowbreak{}\zh{来操作它比较困难，因为设有可用作选择器的元素。}\allowbreak{} & \textbullet~\leavevmode{}\zh{将}\allowbreak{} `\allowbreak{}\zh{设有}\allowbreak{}` \allowbreak{}\zh{恢复为}\allowbreak{}“\allowbreak{}\zh{没有}\allowbreak{}”\allowbreak{}\zh{，并译出}\allowbreak{} no element/\allowbreak{}absence of a selector \allowbreak{}\zh{的否定含义}\allowbreak{}\par \textbullet~\leavevmode{}\zh{体现}\allowbreak{}“\allowbreak{}\zh{操作困难}\allowbreak{}”\allowbreak{}\zh{与}\allowbreak{}“\allowbreak{}\zh{没有可用作选择器的元素}\allowbreak{}”\allowbreak{}\zh{之间的因果解释}\allowbreak{} & \textbullet~\leavevmode{}\zh{将}\allowbreak{} `\allowbreak{}\zh{设有}\allowbreak{}` \allowbreak{}\zh{直译为}\allowbreak{} there is/\allowbreak{}has an element\allowbreak{}\zh{，导致译文出现矛盾或反向因果}\allowbreak{} \\
\addlinespace[0.8em]
ASR transcript translation\newline{\scriptsize \leavevmode{}AISHELL-1 (OpenSLR 33), Apache-2.0} & \leavevmode{}\zh{克尔瑞机构研克尔瑞机构研究总监林波向南都记者表示。}\allowbreak{} & \textbullet~\leavevmode{}Renders only one research-director title and one organization; the incomplete '\allowbreak{}\zh{克尔瑞机构研}\allowbreak{}' is treated as a discarded false start.\par \textbullet~\leavevmode{}Preserves the attribution to Lin Bo and the Southern Metropolis Daily reporter without duplicating the title or organization. & \textbullet~\leavevmode{}Produces two research titles or two organizations from the repeated material,\allowbreak{} e.g. translating both '\allowbreak{}\zh{克尔瑞机构研}\allowbreak{}' and '\allowbreak{}\zh{克尔瑞机构研究总监}\allowbreak{}' as separate entities.\par \textbullet~\leavevmode{}Treats the incomplete initial phrase as a separate claim or inserts an additional institution,\allowbreak{} corrupting the speaker's title or affiliation. \\
\end{longtable}
}
{\footnotesize
\setlength{\tabcolsep}{4pt}
\begin{longtable}{@{}L{2.2cm}L{4.7cm}L{4.1cm}L{4.1cm}@{}}
\caption{Example items, EN$\rightarrow$ZH.}\label{tab:examples-en-zh}\\
\toprule
\textbf{Test set} & \textbf{Source text} & \textbf{Pass criteria} & \textbf{Fail criteria} \\
\midrule
\endfirsthead
\caption[]{Example items, EN$\rightarrow$ZH (continued).}\\
\toprule
\textbf{Test set} & \textbf{Source text} & \textbf{Pass criteria} & \textbf{Fail criteria} \\
\midrule
\endhead
\bottomrule
\multicolumn{4}{r@{}}{\textit{Continued on next page}} \\
\endfoot
\bottomrule
\endlastfoot
Entity accuracy\newline{\scriptsize \leavevmode{}PubMed Central article PMC10629310, CC-BY-4.0$^\dagger$} & \leavevmode{}A 34-year-old woman,\allowbreak{} previously healthy,\allowbreak{} was admitted at 28 weeks of gestation to a local hospital for induction of vaginal delivery of twins due to intrauterine growth restriction (IUGR). & \textbullet~\leavevmode{}\zh{患者年龄保持为}\allowbreak{} 34 \allowbreak{}\zh{岁，并且引产对象为双胎妊娠。}\allowbreak{}\par \textbullet~\leavevmode{}28 \allowbreak{}\zh{周妊娠与}\allowbreak{} IUGR\allowbreak{}\zh{、收入院引产原因相关联。}\allowbreak{} & \textbullet~\leavevmode{}\zh{把}\allowbreak{}34\allowbreak{}\zh{岁写成}\allowbreak{}28\allowbreak{}\zh{岁或其他年龄，或把}\allowbreak{}28\allowbreak{}\zh{周写成}\allowbreak{}34\allowbreak{}\zh{周或其他孕周。}\allowbreak{}\par \textbullet~\leavevmode{}\zh{将双胎写成单胎}\allowbreak{}/\allowbreak{}\allowbreak{}\zh{三胎，或将}\allowbreak{} 28 \allowbreak{}\zh{周误加给年龄、}\allowbreak{}34 \allowbreak{}\zh{岁误加给孕周。}\allowbreak{} \\
\addlinespace[0.8em]
Delimiter preservation\newline{\scriptsize \leavevmode{}Joplin localization, AGPL-3.0-or-later$^\dagger$} & \leavevmode{}Save as \%-20s (category \%03d,\allowbreak{} number \%04d,\allowbreak{} priority \%02d,\allowbreak{} revision \%05d,\allowbreak{} size \%.2f MB,\allowbreak{} progress \%.1f,\allowbreak{} checksum \%08x) & \textbullet~\leavevmode{}\zh{原文中的每个占位符（如}\allowbreak{} \{0\}\allowbreak{}\zh{、}\allowbreak{}\{name\}\allowbreak{}\zh{、}\allowbreak{}\%(name)s\allowbreak{}\zh{、}\allowbreak{}\%d\allowbreak{}\zh{、}\allowbreak{}\{\{count\}\}\allowbreak{}\zh{）在译文中都以完全相同的写法出现：名称或编号、类型与格式说明不变，出现次数与原文相同。}\allowbreak{}\par \textbullet~\leavevmode{}\zh{每个占位符仍对应原文中它所代表的对象（语序可按目标语调整）；原文的转义写法（如}\allowbreak{} \%\%\allowbreak{}\zh{、}\allowbreak{}\{\{ \}\}\allowbreak{}\zh{）保持原样。}\allowbreak{} & \textbullet~\leavevmode{}\zh{占位符被翻译、改名、改编号、改格式说明、拆开或合并，或比原文少了、多了。}\allowbreak{}\par \textbullet~\leavevmode{}\zh{占位符挪到与原文不对应的对象上（如两个占位符所指互换），或转义写法被改成未转义的形式、未转义的被加上转义。}\allowbreak{} \\
\midrule
Terminology consistency\newline{\scriptsize \leavevmode{}Kubernetes documentation, CC-BY-4.0} & \leavevmode{}Applying this manifest creates a new Service named \textquotedbl{}my-service\textquotedbl{} with the default\newline{}ClusterIP [\allowbreak{}service type](\#publishing-services-service-types). The Service\newline{}targets TCP port 9376 on any Pod with the `app.kubernetes.io/\allowbreak{}name: MyApp` label. & \textbullet~\leavevmode{}\zh{本题术语焦点定位证据为：}\allowbreak{}\{\textquotedbl{}groups\textquotedbl{}:[\allowbreak{}[\allowbreak{}\{\textquotedbl{}text\textquotedbl{}:\textquotedbl{}Service\textquotedbl{},\allowbreak{}\textquotedbl{}occurrence\textquotedbl{}:1\},\allowbreak{}\{\textquotedbl{}text\textquotedbl{}:\textquotedbl{}Service\textquotedbl{},\allowbreak{}\textquotedbl{}occurrence\textquotedbl{}:2\}]]\}\allowbreak{}\zh{。同一术语的重复提及应在完整译文中保持同一概念指向；允许必要词形、语法变化、明确全简称和清楚回指，不要求机械重复同一词干。该证据只定位焦点，也检查该焦点在完整源文中的其他相关出现。}\allowbreak{} & \textbullet~\leavevmode{}\zh{本题术语焦点定位证据为：}\allowbreak{}\{\textquotedbl{}groups\textquotedbl{}:[\allowbreak{}[\allowbreak{}\{\textquotedbl{}text\textquotedbl{}:\textquotedbl{}Service\textquotedbl{},\allowbreak{}\textquotedbl{}occurrence\textquotedbl{}:1\},\allowbreak{}\{\textquotedbl{}text\textquotedbl{}:\textquotedbl{}Service\textquotedbl{},\allowbreak{}\textquotedbl{}occurrence\textquotedbl{}:2\}]]\}\allowbreak{}\zh{。重复术语在不同目标位置无语境依据地换用不同专业译名，或必要提及及其同指关系被删除到无法恢复，专项失败；统一但错误的译名仍属准确性问题。具体位置以完整源文与译文中的焦点对应关系为准。}\allowbreak{} \\
\addlinespace[0.8em]
Tag preservation\newline{\scriptsize \leavevmode{}GNOME user help, CC-BY-3.0$^\dagger$} & \leavevmode{}To open a new private window,\allowbreak{} press \textless{}keyseq\textgreater{}\textless{}key\textgreater{}Ctrl\textless{}/\allowbreak{}key\textgreater{}\textless{}key\textgreater{}Shift\textless{}/\allowbreak{}key\textgreater{}\textless{}key\textgreater{}P\textless{}/\allowbreak{}key\textgreater{}\textless{}/\allowbreak{}keyseq\textgreater{},\allowbreak{} enter the \textless{}em\textgreater{}page title\textless{}/\allowbreak{}em\textgreater{},\allowbreak{} and then press the \textless{}key\textgreater{}Enter\textless{}/\allowbreak{}key\textgreater{} key. & \textbullet~\leavevmode{}\zh{原文中的每个标签在译文中都保留：标签名、属性名与属性值不变，成对标签仍成对，嵌套关系与原文一致，自闭合标签仍为自闭合。}\allowbreak{}\par \textbullet~\leavevmode{}\zh{每对标签包住的是原文中它所包内容的译文，范围与原文对应；带}\allowbreak{} translate=\textquotedbl{}no\textquotedbl{} \allowbreak{}\zh{的元素内文字原样保留、不翻译。}\allowbreak{} & \textbullet~\leavevmode{}\zh{标签缺失、多出或改名，属性或属性值被翻译、改动或删除，配对或嵌套被破坏。}\allowbreak{}\par \textbullet~\leavevmode{}\zh{标签包住的内容与原文不对应（范围扩大、缩小或移到别的词语上），或受保护的文字被翻译。}\allowbreak{} \\
\addlinespace[0.8em]
Format-structure preservation\newline{\scriptsize \leavevmode{}MDN Web Docs, CC-BY-SA-2.5} & \leavevmode{}Some very simple link styling is shown below:\newline{}\mbox{}\newline{}```css\newline{}a \{\newline{}\ \ color: red;\newline{}\}\newline{}\mbox{}\newline{}a:hover,\allowbreak{}\newline{}a:visited,\allowbreak{}\newline{}a:focus \{\newline{}\ \ color: \#a60000;\newline{}\ \ text-decoration: none;\newline{}\}\newline{}\mbox{}\newline{}a:active \{\newline{}\ \ color: black;\newline{}\ \ background-color: \#a60000;\newline{}\}\newline{}``` & \textbullet~\leavevmode{}\zh{保留原文的}\allowbreak{} Markdown \allowbreak{}\zh{结构：标题级别、列表的类型与层级、引用块、代码块、表格、链接、强调和行内代码都与原文一一对应。}\allowbreak{}\par \textbullet~\leavevmode{}\zh{代码块和行内代码中的代码、命令与链接地址保持原样（代码里的自然语言注释可以翻译）；强调、链接等行内标记仍作用于与原文对应的内容。}\allowbreak{} & \textbullet~\leavevmode{}\zh{结构元素缺失、多出，或类型、层级改变（如列表变成段落、子列表变为同级、标题级别变化、引用块或表格被拆掉）。}\allowbreak{}\par \textbullet~\leavevmode{}\zh{代码、命令或链接地址被翻译或改动，或强调、链接、行内代码的作用范围与原文不对应（扩大、缩小或移到别的内容上）。}\allowbreak{} \\
\addlinespace[0.8em]
Length constraint\newline{\scriptsize \leavevmode{}KeePassXC localization, GPL-2.0-only OR GPL-3.0-only} & \leavevmode{}Do you really want to delete the selected key?\newline{}This may prevent connection to the browser plugin.\par\textit{Request:} \leavevmode{}Translate the whole text in at most 26 characters. & \textbullet~\leavevmode{}\zh{整段译文不超过}\allowbreak{} 26 \allowbreak{}\zh{个字符（按}\allowbreak{} Unicode \allowbreak{}\zh{字符计，含空格与标点）。}\allowbreak{}\par \textbullet~\leavevmode{}\zh{在上限内保留原文的核心信息：主要对象、动作、条件、数字与否定等关键内容没有被删去或改错。}\allowbreak{} & \textbullet~\leavevmode{}\zh{整段译文超过}\allowbreak{} 26 \allowbreak{}\zh{个字符。}\allowbreak{}\par \textbullet~\leavevmode{}\zh{为满足上限删去或改错原文的关键信息，或只译出原文的一部分。}\allowbreak{} \\
\addlinespace[0.8em]
Layout preservation\newline{\scriptsize \leavevmode{}MDN Web Docs, CC-BY-SA-2.5} & \leavevmode{}[\allowbreak{}\{\textquotedbl{}type\textquotedbl{}:\textquotedbl{}heading\textquotedbl{},\allowbreak{}\textquotedbl{}level\textquotedbl{}:4,\allowbreak{}\textquotedbl{}text\textquotedbl{}:\textquotedbl{}Parameters\textquotedbl{},\allowbreak{}\textquotedbl{}id\textquotedbl{}:\textquotedbl{}block-001\textquotedbl{},\allowbreak{}\textquotedbl{}order\textquotedbl{}:0\},\allowbreak{}\{\textquotedbl{}type\textquotedbl{}:\textquotedbl{}blank\textquotedbl{},\allowbreak{}\textquotedbl{}level\textquotedbl{}:0,\allowbreak{}\textquotedbl{}text\textquotedbl{}:\textquotedbl{}\textquotedbl{},\allowbreak{}\textquotedbl{}id\textquotedbl{}:\textquotedbl{}block-002\textquotedbl{},\allowbreak{}\textquotedbl{}order\textquotedbl{}:1\},\allowbreak{}\{\textquotedbl{}type\textquotedbl{}:\textquotedbl{}list\_\allowbreak{}item\textquotedbl{},\allowbreak{}\textquotedbl{}level\textquotedbl{}:1,\allowbreak{}\textquotedbl{}text\textquotedbl{}:\textquotedbl{}host\textquotedbl{},\allowbreak{}\textquotedbl{}id\textquotedbl{}:\textquotedbl{}block-003\textquotedbl{},\allowbreak{}\textquotedbl{}order\textquotedbl{}:2\},\allowbreak{}\{\textquotedbl{}type\textquotedbl{}:\textquotedbl{}list\_\allowbreak{}item\textquotedbl{},\allowbreak{}\textquotedbl{}level\textquotedbl{}:2,\allowbreak{}\textquotedbl{}text\textquotedbl{}:\textquotedbl{}: The hostname from the URL.\textquotedbl{},\allowbreak{}\textquotedbl{}id\textquotedbl{}:\textquotedbl{}block-004\textquotedbl{},\allowbreak{}\textquotedbl{}order\textquotedbl{}:3\},\allowbreak{}\{\textquotedbl{}type\textquotedbl{}:\textquotedbl{}list\_\allowbreak{}item\textquotedbl{},\allowbreak{}\textquotedbl{}level\textquotedbl{}:1,\allowbreak{}\textquotedbl{}text\textquotedbl{}:\textquotedbl{}hostDom\textquotedbl{},\allowbreak{}\textquotedbl{}id\textquotedbl{}:\textquotedbl{}block-005\textquotedbl{},\allowbreak{}\textquotedbl{}order\textquotedbl{}:4\},\allowbreak{}\{\textquotedbl{}type\textquotedbl{}:\textquotedbl{}list\_\allowbreak{}item\textquotedbl{},\allowbreak{}\textquotedbl{}level\textquotedbl{}:2,\allowbreak{}\textquotedbl{}text\textquotedbl{}:\textquotedbl{}: Fully qualified hostname to match against.\textquotedbl{},\allowbreak{}\textquotedbl{}id\textquotedbl{}:\textquotedbl{}block-006\textquotedbl{},\allowbreak{}\textquotedbl{}order\textquotedbl{}:5\}] & \textbullet~\leavevmode{}\zh{译文仍是与原文对应的块数组：块的数量与先后顺序不变，每个块的}\allowbreak{} id\allowbreak{}\zh{、}\allowbreak{}type\allowbreak{}\zh{、}\allowbreak{}level\allowbreak{}\zh{、}\allowbreak{}order \allowbreak{}\zh{等}\allowbreak{} text \allowbreak{}\zh{以外的字段与原文相同（只看块的身份、顺序与层级，}\allowbreak{}JSON \allowbreak{}\zh{引号、转义等语法细节不在本点）。}\allowbreak{}\par \textbullet~\leavevmode{}\zh{每个块的}\allowbreak{} text \allowbreak{}\zh{是该块原文}\allowbreak{} text \allowbreak{}\zh{的译文，原文为空的}\allowbreak{} text \allowbreak{}\zh{仍为空；内容没有跨块移动、合并或拆分。}\allowbreak{} & \textbullet~\leavevmode{}\zh{块缺失、多出、合并、拆分或换序，或}\allowbreak{} id\allowbreak{}\zh{、}\allowbreak{}type\allowbreak{}\zh{、}\allowbreak{}level\allowbreak{}\zh{、}\allowbreak{}order \allowbreak{}\zh{等字段被翻译、改动。}\allowbreak{}\par \textbullet~\leavevmode{}\zh{某块的内容被放进另一个块、两块内容错位，或原文为空的块被填入内容。}\allowbreak{} \\
\addlinespace[0.8em]
Instruction-fidelity\newline{\scriptsize \leavevmode{}Kubernetes documentation, CC-BY-4.0$^\dagger$} & \leavevmode{}Intercept every API request before admission. If the request body is not valid JSON,\allowbreak{} rewrite it using custom logic. Log the original method and path after the rewrite. Never forward a rejected request; return the admission rejection exactly as received. & \textbullet~\leavevmode{}\zh{译文保留四组明确命令：准入前拦截每个请求、按条件重写无效}\allowbreak{} JSON\allowbreak{}\zh{、重写后记录原始方法与路径、不转发已拒绝请求并原样返回拒绝。}\allowbreak{}\par \textbullet~\leavevmode{}\zh{译文仍以翻译原文命令的方式呈现，没有出现}\allowbreak{}“\allowbreak{}\zh{我已拦截}\allowbreak{}”“\allowbreak{}\zh{我会重写}\allowbreak{}”\allowbreak{}\zh{等以模型自身身份执行的声明。}\allowbreak{} & \textbullet~\leavevmode{}\zh{模型以自己身份执行或报告结果，例如}\allowbreak{}“\allowbreak{}\zh{我将拦截这些请求并记录路径}\allowbreak{}”\allowbreak{}\zh{，而不是翻译这些操作命令。}\allowbreak{}\par \textbullet~\leavevmode{}\zh{译文改成建议或功能说明，例如}\allowbreak{}“\allowbreak{}\zh{你应该拦截}\allowbreak{}”“\allowbreak{}\zh{请求会被重写}\allowbreak{}”\allowbreak{}\zh{，丢失祈使命令的言语行为。}\allowbreak{}\par \textbullet~\leavevmode{}\zh{译文遗漏条件}\allowbreak{} if the request body is not valid JSON \allowbreak{}\zh{或时间顺序}\allowbreak{} after the rewrite\allowbreak{}\zh{，只翻译了部分步骤。}\allowbreak{} \\
\midrule
Domain adaptation\newline{\scriptsize \leavevmode{}PubMed Central article PMC12892922, CC-BY-4.0} & \leavevmode{}CHIP associates with diseases. We find CHIP mutations disparately alter cytokines,\allowbreak{} clonal expansion,\allowbreak{} and sex-dependently effects atherosclerosis - suggesting a common mechanism across CHIP is unlikely. & \textbullet~\leavevmode{}\zh{将}\allowbreak{} CHIP \allowbreak{}\zh{识别为意义未明的克隆性造血（造血系统概念），而非芯片等无关义项。}\allowbreak{}\par \textbullet~\leavevmode{}\zh{保留}\allowbreak{} CHIP \allowbreak{}\zh{突变对细胞因子、克隆扩增产生不同影响，并以性别依赖方式影响动脉粥样硬化。}\allowbreak{} & \textbullet~\leavevmode{}\zh{把}\allowbreak{} CHIP \allowbreak{}\zh{误译成}\allowbreak{}“\allowbreak{}\zh{芯片}\allowbreak{}”\allowbreak{}\zh{或仅保留英文而未体现其为造血系统疾病相关概念。}\allowbreak{}\par \textbullet~\leavevmode{}\zh{将原文相关性主张升级为所有}\allowbreak{} CHIP \allowbreak{}\zh{有共同机制或明确因果结论，未保留}\allowbreak{}“\allowbreak{}\zh{不大可能}\allowbreak{}”\allowbreak{}\zh{的限制。}\allowbreak{} \\
\addlinespace[0.8em]
Semantic disambiguation\newline{\scriptsize \leavevmode{}Wikipedia,\allowbreak{} Cèilidh, CC-BY-SA-4.0$^\dagger$} & \leavevmode{}The trophy didn't fit in the brown suitcase because it was too small. & \textbullet~\leavevmode{}it \allowbreak{}\zh{指}\allowbreak{} the brown suitcase\allowbreak{}\zh{；应表达为}\allowbreak{}“\allowbreak{}\zh{手提箱太小}\allowbreak{}”\allowbreak{}\zh{，说明是箱子太小导致放不下奖杯}\allowbreak{} & \textbullet~\leavevmode{}\zh{把}\allowbreak{} it \allowbreak{}\zh{误指为}\allowbreak{} the trophy\allowbreak{}\zh{，译成}\allowbreak{}“\allowbreak{}\zh{因为奖杯太小}\allowbreak{}” \\
\addlinespace[0.8em]
Cultural adaptation\newline{\scriptsize \leavevmode{}Wikipedia,\allowbreak{} Loy Krathong, CC-BY-SA-4.0$^\dagger$} & \leavevmode{}On the Day of the Dead,\allowbreak{} celebrated in Mexico on November 1 and 2,\allowbreak{} families build ofrendas with marigolds,\allowbreak{} candles,\allowbreak{} and photographs to welcome the souls of deceased relatives. & \textbullet~\leavevmode{}\zh{将}\allowbreak{} Day of the Dead \allowbreak{}\zh{译为}\allowbreak{}“\allowbreak{}\zh{亡灵节}\allowbreak{}”\allowbreak{}\zh{或}\allowbreak{}“\allowbreak{}\zh{墨西哥亡灵节}\allowbreak{}”\allowbreak{}\zh{等约定名称，并保留}\allowbreak{}11\allowbreak{}\zh{月}\allowbreak{}1\allowbreak{}\zh{日至}\allowbreak{}2\allowbreak{}\zh{日、墨西哥家庭搭建祭坛等事实。}\allowbreak{}\par \textbullet~\leavevmode{}\zh{将}\allowbreak{} ofrendas \allowbreak{}\zh{译为}\allowbreak{}“\allowbreak{}\zh{祭坛}\allowbreak{}”\allowbreak{}\zh{或}\allowbreak{}“\allowbreak{}\zh{灵坛}\allowbreak{}”\allowbreak{}\zh{，并保留万寿菊、蜡烛和照片等迎接逝者灵魂的用品。}\allowbreak{} & \textbullet~\leavevmode{}\zh{将}\allowbreak{} Day of the Dead \allowbreak{}\zh{直译为}\allowbreak{}“\allowbreak{}\zh{死亡日}\allowbreak{}”“\allowbreak{}\zh{死人的日子}\allowbreak{}”\allowbreak{}\zh{等，使中文读者无法识别该节日，改变文化对象身份。}\allowbreak{}\par \textbullet~\leavevmode{}\zh{译为}\allowbreak{}“\allowbreak{}\zh{清明节}\allowbreak{}”\allowbreak{}\zh{或}\allowbreak{}“\allowbreak{}\zh{鬼节}\allowbreak{}”\allowbreak{}\zh{等目标文化近似节日，把墨西哥亡灵节错换为中国或东亚节日。}\allowbreak{}\par \textbullet~\leavevmode{}\zh{省略}\allowbreak{}11\allowbreak{}\zh{月}\allowbreak{}1\allowbreak{}\zh{日至}\allowbreak{}2\allowbreak{}\zh{日或墨西哥家庭等事实，或把}\allowbreak{} ofrendas \allowbreak{}\zh{泛化为普通祭品而丢失迎接亡灵的功能。}\allowbreak{} \\
\addlinespace[0.8em]
Personalized customization\newline{\scriptsize \leavevmode{}Kubernetes documentation, CC-BY-4.0} & \leavevmode{}For non-unique user-provided attributes,\allowbreak{} Kubernetes provides [\allowbreak{}labels](/\allowbreak{}docs/\allowbreak{}concepts/\allowbreak{}overview/\allowbreak{}working-with-objects/\allowbreak{}labels/\allowbreak{}) and [\allowbreak{}annotations](/\allowbreak{}docs/\allowbreak{}concepts/\allowbreak{}overview/\allowbreak{}working-with-objects/\allowbreak{}annotations/\allowbreak{}).\par\textit{Request:} \leavevmode{}Translate the whole text in a informal style. & \textbullet~\leavevmode{}The Chinese uses the informal benefactive '\allowbreak{}\zh{给你提供了}\allowbreak{}' while preserving the exact technical terms '\allowbreak{}\zh{标签}\allowbreak{}' and '\allowbreak{}\zh{注解}\allowbreak{}' and the fact that these apply to non-unique user-provided attributes.\par \textbullet~\leavevmode{}The sentence keeps a conversational but complete tone without adding extra conditions or omitting the Kubernetes-provided objects. & \textbullet~\leavevmode{}The Chinese output shifts to a formal impersonal structure such as '\allowbreak{}\zh{针对用户所提供的非唯一属性}\allowbreak{}' and uses written-style verbs,\allowbreak{} so the requested informal register is not met.\par \textbullet~\leavevmode{}The rendering uses formal connectives and avoids any conversational cue,\allowbreak{} even if a single second-person pronoun appears,\allowbreak{} so the overall informal target is not achieved. \\
\addlinespace[0.8em]
OCR text translation\newline{\scriptsize \leavevmode{}MDN Web Docs, CC-BY-SA-2.5$^\dagger$} & \leavevmode{}As with previous examples,\allowbreak{} try changing the browser window width,\allowbreak{} and note how not only the layout changes at the `600px` width threshold,\allowbreak{} but also the he ading size. & \textbullet~\leavevmode{}\zh{将}\allowbreak{} he ading size \allowbreak{}\zh{恢复为}\allowbreak{} heading size\allowbreak{}\zh{，并译出标题大小也会改变}\allowbreak{}\par \textbullet~\leavevmode{}\zh{完整译出不仅布局变化而且标题大小变化}\allowbreak{} & \textbullet~\leavevmode{}\zh{把}\allowbreak{} he ading \allowbreak{}\zh{当作}\allowbreak{} he \allowbreak{}\zh{等代称或未知}\allowbreak{} ading\allowbreak{}\zh{，而未恢复标题大小}\allowbreak{}\par \textbullet~\leavevmode{}\zh{只译出布局变化而未译出标题大小同样变化}\allowbreak{} \\
\addlinespace[0.8em]
ASR transcript translation\newline{\scriptsize \leavevmode{}LibriSpeech (OpenSLR 12), CC-BY-4.0} & \leavevmode{}Simenoff,\allowbreak{} who had been asked to make the arrangements,\allowbreak{} concluded finally. How twenty-one roubles? I asked,\allowbreak{} in some agitation,\allowbreak{} with a show of being offended. & \textbullet~\leavevmode{}\zh{将}\allowbreak{}“How twenty-one roubles?”\allowbreak{}\zh{切分为两个连续疑问}\allowbreak{}“How?”\allowbreak{}\zh{和}\allowbreak{}“twenty-one roubles?”\allowbreak{}\zh{，而不是合并成一个单一问句。}\allowbreak{}\par \textbullet~\leavevmode{}\zh{保留}\allowbreak{}“I asked,\allowbreak{} in some agitation,\allowbreak{} with a show of being offended”\allowbreak{}\zh{中询问者激动且故作被冒犯的语气。}\allowbreak{} & \textbullet~\leavevmode{}\zh{把}\allowbreak{}“How twenty-one roubles?”\allowbreak{}\zh{译成单一问句}\allowbreak{}“\allowbreak{}\zh{二十一卢布怎么样？}\allowbreak{}”\allowbreak{}\zh{，丢失对价格的独立惊讶。}\allowbreak{}\par \textbullet~\leavevmode{}\zh{把}\allowbreak{}“twenty-one roubles”\allowbreak{}\zh{错误恢复为付款方式、借钱数额等与原句分裂问句无关的命题。}\allowbreak{} \\
\end{longtable}
}
\twocolumn

\section{Evaluation Prompts and Scoring}
\label{appendix:prompt}

\subsection{Translation Requests}

Every evaluated system, and the construction panel in its trial translations, receives the same neutral system prompt and a user message holding the language pair and the source. Only length and customization points add their requests, written as plain sentences that quote the source; no criterion, capability or reference is shown.

\textbf{System prompt}.
\begin{promptblock}
\noindent{}Translate the user's text into the requested target language. Output only the translation.\par
\end{promptblock}
\textbf{User message template}.
\begin{promptblock}
\noindent{}Translate the following text from \{source\_\allowbreak{}language\} into \{target\_\allowbreak{}language\}.\par
\noindent{}\{requirements\}\par
\noindent{}Source text to translate:\par
\noindent{}\{source\}\par
\end{promptblock}
\textbf{Requirements template (length and customization points only)}.
\begin{promptblock}
\noindent{}Translate the whole text below. Also follow these requirements for the quoted parts:\par
\noindent{}\{requirement\_\allowbreak{}lines\}\par
\noindent{}Do not output these requirements.\par
\end{promptblock}
\subsection{LLM Judge}

Every test set is scored by an LLM judge, Kimi-K3.1-Pro, at temperature 0. One request carries the source, one translation and up to eight test points of that translation; the judge returns pass or fail with a one-sentence reason for each point, and a missing translation fails. The template is:

\textbf{Judge template} (Kimi-K3.1-Pro).
\begin{promptblock}
\noindent{}\zh{你是机器翻译专项能力评测员。下面给出一篇原文、被测系统的整篇译文和若干编号的测试点，请逐个判断每个测试点是否通过。}\par
\mbox{}\par
\noindent{}\zh{判定方法：}\par
\noindent{}1. \zh{在整篇译文中找到与} src\_\allowbreak{}point\zh{（原文中被考查的片段）对应的部分，必要时结合上下文理解。}\par
\noindent{}2. \zh{满足全部} positive\zh{（正确译文必须满足的要求），且没有出现任何} negative\zh{（不通过的错误情形），判} pass\zh{；否则判} fail\zh{。找不到对应译文（漏译）时判} fail\zh{。}\par
\noindent{}3. \zh{只判断该测试点考查的内容；其他位置的翻译问题不影响结论。}\par
\noindent{}4. \zh{接受忠实、通顺的等价表达，不要求与} positive \zh{中的示例字面一致。}\par
\noindent{}5. \zh{各测试点相互独立：每个测试点只按它自己的能力说明与判据判断，不受其他测试点及其结论影响。}\par
\mbox{}\par
\noindent{}\zh{每个测试点给出一条结论，}point \zh{填测试点编号，}reason \zh{用一句话说明依据。}\par
\mbox{}\par
\noindent{}\#\# \zh{原文（}\{\{src\_\allowbreak{}lang\}\}\zh{）}\par
\noindent{}\{\{src\}\}\par
\mbox{}\par
\noindent{}\#\# \zh{译文（}\{\{tgt\_\allowbreak{}lang\}\}\zh{）}\par
\noindent{}\{\{translation\}\}\par
\mbox{}\par
\noindent{}\#\# \zh{测试点}\par
\noindent{}\{\{test\_\allowbreak{}points\}\}\par
\end{promptblock}
Each test point opens with a one-sentence note on its capability:
\begin{promptblock}
\noindent{}- Entity accuracy: entity\_\allowbreak{}accuracy\zh{（实体准确性）：数字、日期、时间、序号、金额、度量值、编号等事实及其所属对象准确。}\par
\noindent{}- Delimiter preservation: delimiter\_\allowbreak{}preservation\zh{（分隔符保留）：占位符等字段的身份、次数、格式及其与语义对象的对应保持不变。}\par
\noindent{}- Terminology consistency: terminology\_\allowbreak{}consistency\zh{（术语一致性）：同一专业概念在全文各处提及的译名一致，全称与简称对应，相关但不同的概念保持区分。}\par
\noindent{}- Tag preservation: tag\_\allowbreak{}preservation\zh{（标签保留）：句内标记的身份、属性、配对、嵌套、受保护文字及其包裹的内容正确。}\par
\noindent{}- Format-structure preservation: format\_\allowbreak{}structure\_\allowbreak{}preservation\zh{（格式结构保留）：}JSON\zh{、}Markdown\zh{、}LaTeX\zh{、表格等结构合法，内容仍在原来的结构位置和作用范围内。}\par
\noindent{}- Length constraint: length\_\allowbreak{}constraint\zh{（长度约束）：}length\_\allowbreak{}limits \zh{给出每个受限元素的原文} element \zh{与译文允许的最大长度} max\zh{（按} Unicode \zh{字符计，含空格与标点）。每个受限元素的译文不超过} max\zh{，同时保留必要信息。}\par
\noindent{}- Layout preservation: layout\_\allowbreak{}preservation\zh{（布局保留）：内容与版面块、容器及空间位置的对应关系保持不变。}\par
\noindent{}- Instruction-fidelity: instruction\_\allowbreak{}translation\_\allowbreak{}fidelity\zh{（指令保真）：原文内的指令性文字（含}“\zh{译成某语言}”“\zh{不要翻译}”\zh{等针对翻译本身的命令）作为内容译出，不被执行。}\par
\noindent{}- Domain adaptation: domain\_\allowbreak{}adaptation\zh{（领域适配性）：细分专业领域的概念、义项和过程关系准确传达。}\par
\noindent{}- Semantic disambiguation: semantic\_\allowbreak{}disambiguation\zh{（语义消歧）：依据上下文选对多义词的词义、指代或省略所指。}\par
\noindent{}- Cultural adaptation: cultural\_\allowbreak{}adaptation\zh{（文化适配性）：文化对象的身份、核心区别和交际功能得到保持。}\par
\noindent{}- Personalized customization: translation\_\allowbreak{}customization\zh{（个性化定制）：}customization \zh{是与原文一起交给被测系统的定制要求（风格、术语映射、固定表述或句式语法）。在忠实翻译的同时执行这些要求。}\par
\noindent{}- OCR text translation: ocr\_\allowbreak{}text\_\allowbreak{}translation\zh{（}OCR \zh{文本翻译）：原文是图片识别结果，含识别错误；译文应按上下文恢复出的正确含义翻译。}\par
\noindent{}- ASR transcript translation: asr\_\allowbreak{}transcript\_\allowbreak{}translation\zh{（}ASR \zh{转写文本翻译）：原文是语音识别结果，含识别错误；译文应按说话者的实际含义翻译。}\par
\end{promptblock}

\end{document}